\documentclass[letterpaper]{article}
\usepackage[preprint]{aaai2027}
\usepackage[hyphens]{url}
\usepackage{graphicx}
\usepackage{natbib}
\usepackage{caption}
\usepackage{booktabs}
\usepackage{amsmath,amssymb}
\usepackage{multirow}

\newcommand{\srPushT}{64\%}                                
\newcommand{\aurocBcoh}{$0.687\pm0.039$}                   
\newcommand{\aurocStac}{$0.692\pm0.054$}                   
\newcommand{\aurocDisp}{$0.585\pm0.013$}
\newcommand{\aurocOod}{$0.567\pm0.072$}
\newcommand{\retainedAtSeventy}{72\%}                      

\title{Knowing When to Yield: An Anatomy of Runtime Failure Alarms\\
for Chunked Diffusion Policies}
\author{Rui Zhu\textsuperscript{1}, Gaoyuan Du\textsuperscript{2},
Ivy Liang\textsuperscript{1}, Ruixuan Liu\textsuperscript{1},\\
Jian Cui\textsuperscript{3}, Xurui Li\textsuperscript{4},
Chen Xiong\textsuperscript{5}, Zihao Wang\textsuperscript{6},\\
Chenchao Zhao\textsuperscript{7}, Yuchu Liu\textsuperscript{1},
Haixu Tang\textsuperscript{8}}
\affiliations{
\textsuperscript{1}Yale University\quad
\textsuperscript{2}University of Tennessee, Knoxville\\
\textsuperscript{3}University of Illinois Urbana-Champaign\quad
\textsuperscript{4}Ant Group\quad
\textsuperscript{5}The Chinese University of Hong Kong\\
\textsuperscript{6}Nanyang Technological University\quad
\textsuperscript{7}Independent Researcher\quad
\textsuperscript{8}Indiana University Bloomington}

\copyrighttext{Accepted at the 41st AAAI Conference on Artificial Intelligence
(AAAI 2027).}

\begin{document}
\maketitle

\begin{abstract}
Runtime failure alarms for generative robot policies are often evaluated separately from
the decisions they support. We audit training-free alarms for frozen, chunked diffusion
policies under duration-aware evaluation and downstream decision use. On early-terminating
manipulation benchmarks, episode length alone achieves AUROC at least 0.997, and
max-aggregated scores often sit near a length-preserving permutation null. We use this
null as a diagnostic and evaluate eventual-outcome prediction among episodes still running
at a fixed decision time, using landmarking from survival analysis. Across Push-T and
robomimic Square and Can, the useful signal family depends on the evaluated regime.
Strong Push-T shows limited discrimination at replan 8; strong Can has higher rollout-level
coherence discrimination but weak replan-8 prediction, improving at later tested horizons.
Retrospective selective deferral enriches retained success and can occur earlier than
timeouts, without establishing realized fallback success. Alarm-triggered naive resampling
changes success by $+0.25$ percentage points in 2{,}000 paired episodes (95\% CI
$[-2.4,+2.9]$), providing no statistically detectable benefit for the tested rule. The
study separates retrospective discrimination, decision-time prediction, and downstream use.
\end{abstract}

\section{Introduction}
Chunked generative policies --- diffusion policies and their flow and transformer relatives ---
predict a short horizon of actions and execute a sub-window before replanning
\citep{chi2023diffusion,zhao2023act}. Deployed, they fail in characteristic ways:
\emph{compounding error} as the executed trajectory drifts off-distribution, and
\emph{chunk-boundary mode-jumps} where a fresh chunk commits to a different behavior mode
than the one being executed \citep{liu2024bid}.

A rapidly growing literature detects such failures at runtime. Sentinel's STAC statistic
\citep{agia2024sentinel} monitors the statistical distance between overlapping \emph{fresh}
action distributions at consecutive prediction steps, with an alarm threshold calibrated as a
quantile over successful rollouts. FAIL-Detect \citep{xu2025faildetect} frames detection as
sequential OOD monitoring with conformal bands. FIPER \citep{fiper2025}, action-space probes
\citep{actprobe2026}, and VLA-feature monitors \citep{safe2025} extend the family
(we mark 2026 arXiv entries as concurrent work throughout). These works study runtime alarms, including calibration and online operating metrics;
our audit addresses the distinct question of how duration-dependent observation affects
rollout discrimination and its interpretation for downstream decisions.

Some works do reach beyond the alarm: ARMADA \citep{armada2025} hands control to a human
on detection, and recent systems pause or steer policies on triggers
\citep{patch2026,dynaguide2025,itps2025}. But each evaluates its own signal, on its own
tasks, for one downstream use. Missing is a \emph{unified, controlled} quantification:
given one calibrated alarm family on one protocol, which downstream decisions does the
alarm actually support? This paper provides that audit, organized around three questions;
\emph{it is not a new-detector paper}. Our thesis is that runtime alarms should be
evaluated at the time they are used: under decision-time evaluation many rollout-level
gains shrink, while selective deferral and naive resampling have different measured
benefits and limitations in the tested settings.

\textbf{Q1: Does anchoring the monitor to the executing plan help?} STAC compares fresh
samples against fresh samples, whereas the quantity that matters at execution time is
arguably whether the policy still supports \emph{the plan being executed}. We instantiate
this as \emph{boundary coherence}: the distance from the committed continuation to the
fresh samples, sharpest as distance to the \emph{nearest} fresh mode. The quantity is not
new --- it coincides with BID's backward-coherence selection objective \citep{liu2024bid}
and ActProbe's overlap-MSE feature \citep{actprobe2026}, and conformal calibration is
standard --- so we treat it not as a contribution but as the natural execution-anchored
\emph{baseline}, compared head-to-head with STAC-style set distances (energy, RBF-MMD,
Chamfer; max/mean/CUSUM aggregation), sample dispersion, and embedding-OOD, under one
protocol and identical calibration.

\textbf{Q2: How should detection be evaluated?} On benchmarks where success ends the episode
(Push-T, robomimic), episode length is highly predictive: a ``detector'' that counts replans achieves AUROC at least 0.997. Cumulative scores --- including the CUSUM aggregation used in
prior work --- inherit much of this leakage. This is the \emph{informative censoring}
problem of survival analysis \citep{kalbfleisch2002survival}: observation time is
determined by the outcome itself. We adopt the classical remedy --- a
\emph{prefix-conditional} protocol, the landmarking construction
\citep{anderson1983landmark,vanhouwelingen2007landmark}, with prefix AUROC as the
conditional analogue of time-dependent ROC \citep{heagerty2005survivalroc}: at replan
$W$, among episodes still running, predict the eventual outcome from the first $W$
scores.

\textbf{Q3: What does the alarm buy?} We evaluate both natural downstream uses under
conformal calibration: \emph{yielding} (deferring flagged episodes to a fallback) and
\emph{self-repair} (alarm-triggered training-free re-sampling recovery).

\paragraph{Findings.} All findings concern quasi-static manipulation (Push-T;
robomimic Square and Can), frozen diffusion policies of one architecture, and the
tested signal implementations; the strong regime covers three Push-T seeds and one Can seed.
(i) Duration-aware evaluation separates retrospective discrimination from prediction at
a fixed decision time. Length alone achieves AUROC at least 0.997. Strong Push-T
coherence AUROC at $W{=}8$ is 0.590/0.527/0.603 (dev/A/B); strong Can is 0.578 at
$W{=}8$ but 0.739 at $W{=}12$. These results are task- and horizon-dependent, without
establishing failure onset or bounding other history-based or learned monitors.
(ii) Retrospective signal comparisons depend on the regime. On strong Push-T,
max-aggregated temporal-coherence statistics have seed-mean AUROC 0.68--0.69 over three seeds,
already at $K{=}2$ samples, versus 0.59 for dispersion and 0.57 for embedding-OOD.
The length-preserving permutation null is about 0.64; excesses of $+0.00$--$0.11$
across the coherence family are null-relative diagnostics, not a duration-free
decomposition. Strong Can coherence reaches 0.87 versus a 0.74 null, while the useful
signal family changes in degraded settings (Sec.~\ref{sec:regime}).

(iii) The uses are asymmetric: calibrated deferral
occupies the useful middle of an earliness--selectivity frontier (Sec.~\ref{sec:yield}),
lifting retained success substantially (\srPushT$\to$\retainedAtSeventy{} at 70\% coverage,
replicated across three seeds and on Can), while alarm-triggered \emph{naive re-sampling}
recovery shows no statistically detectable success gain (2{,}000 paired episodes:
$+0.25$pp, 95\% CI $[-2.4,+2.9]$pp), while dense per-step replanning reduces performance
in the tested comparisons. Retained success is conditional on non-deferral; no fallback
controller is executed.

\section{Related Work}
\paragraph{Runtime failure detection.} Sentinel \citep{agia2024sentinel} splits failures into
erratic (STAC) and task-level (VLM) categories; STAC computes KL/MMD between overlapping fresh
action distributions, scores rollouts by CUSUM, and calibrates on successful rollouts with an
FPR guarantee. We audit the action-consistency component only; Sentinel's full system pairs it
with a VLM detector for semantic failures, which is outside our scope and complementary to
our conclusions. FAIL-Detect \citep{xu2025faildetect} distills policy inputs/outputs into scalar
OOD signals with conformal thresholds; our embedding-$k$NN baseline is a monitor \emph{in
the spirit of} their post-hoc score family, and our results do not position FAIL-Detect
itself. Learned detectors --- FIPER's RND+entropy \citep{fiper2025}, ActProbe's
supervised classifier \citep{actprobe2026}, SAFE's VLA-feature probe \citep{safe2025} ---
sit outside our training-free scope and may predict earlier; our claims are scoped to the
family we test (a monitor-by-monitor scope table --- trained or not, label needs,
evaluated here or not --- is in Supplementary~\S F). Complementary diagnostics address
offline action-interface mismatches with learned relational world models
\citep{zhu2026detectingsilentactioninterfacemismatch}; in model security, task-similarity
analysis links backdoor detectability to the relation between nominal and hidden tasks
\citep{tang2022understandingimpactstasksimilarity}. Our results characterize the audited
runtime-signal implementations, without re-evaluating released systems or claiming that
their published rankings change.

\paragraph{Acting on the alarm.} Triggering a fallback on a runtime monitor has a lineage:
novelty-detector-triggered safe navigation \citep{richter2017safe} and conformal
anomaly-triggered reactive planning \citep{sinha2024realtime} precede the recent robot-policy
systems --- ARMADA \citep{armada2025} hands control to a human on detected failure in real
deployments, and PATCH \citep{patch2026} routes a latent-innovation trigger through a
priority menu (hold, self-recovery, peer, human) for ACT-style chunked policies, without
comparing against re-sampling recovery baselines; KnowNo \citep{ren2023knowno} applies
conformal abstention to LLM planners. Richer recovery exists: Rewind-IL
\citep{rewindil2026} pairs a conformal inter-chunk-discrepancy alarm (the same family we
audit) with \emph{state respawning} to verified safe checkpoints --- a directed recovery
which differs from the naive resampling rules evaluated here;
RoboMonkey \citep{robomonkey2025} scales test-time sampling with a learned verifier;
Code-as-Monitor \citep{codeasmonitor2024} compiles constraint monitors; value-guided
retrials
\citep{du2024toerr} explicitly argue that \emph{plain} resampling yields only undirected
retrying, and steering methods \citep{dynaguide2025,itps2025} bias the sampling process with
dynamics models or human signals. Our negative result concerns the tested unguided rules; it does not identify why
they fail or evaluate these directed alternatives. We
adapt the risk--coverage operating-curve view from selective prediction to episodic
visuomotor deferral, adding the earliness axis. Conformal quantiles as switching signals
predate this work (Conformal Policy Learning \citep{huang2023conformalpolicy} switches
policies on calibrated quantiles under distribution shift); we audit the alarm family and
its evaluation, not the switching rule. PATCH, Rewind-IL, and ActProbe
\citep{patch2026,rewindil2026,actprobe2026} are concurrent (2026 arXiv) work.
\paragraph{Test-time execution control.} Temporal ensembling \citep{zhao2023act}, BID
\citep{liu2024bid}, and real-time chunking \citep{rtc2025} modify execution at every step.
Our negative result concerns the \emph{sparse, alarm-triggered} re-sampling variant; our
dense-replanning result documents degradation on the tested strong bases, complementing settings where such selection helps \citep{liu2024bid}.

\section{Problem Setup and Signals}
\label{sec:method}
A frozen chunked policy $\pi$ maps the last $n_o$ observations to a horizon-$H$ action chunk;
the first $L$ actions of the chunk (after the observation offset) are executed before
replanning. Consecutive plans overlap on $m = H - (n_o - 1) - L$ steps. At replan $t$ we draw
$K$ chunks $\{a^k_t\}$ in one batched call and let $c_t$ denote the \emph{committed
continuation}: the tail of the currently-executing chunk on the overlap.

\paragraph{Boundary coherence (execution-anchored).} On the $m$ aligned overlap steps,
$d_k=m^{-1}\sum_{j=1}^{m}\lVert a^k_t[j]-c_t[j]\rVert_2$ and
$\bar a_t[j]=K^{-1}\sum_{k=1}^{K}a_t^k[j]$. Signals are $\min_k d_k$
(\textbf{distmin}, distance to the nearest fresh mode), $\mathrm{mean}_k\,d_k$,
and $\lVert\bar a_t-c_t\rVert$ (freshmean).

High values indicate disagreement with the committed continuation, not an independently
established failure onset. As noted in the
introduction, the quantity coincides with BID's backward-coherence selection objective
\citep{liu2024bid} and ActProbe's overlap-MSE feature \citep{actprobe2026}; what we evaluate
is its use as a calibrated, training-free monitor.

\paragraph{STAC-style baselines.} RBF-MMD (median-heuristic bandwidth from calibration data)
with max/mean/CUSUM aggregation follows \citet{agia2024sentinel} faithfully; energy distance
and symmetric Chamfer are set-distance variants in the same spirit. We omit Sentinel's
sample-based KL variant: $k$NN density-ratio KL estimates are unreliable in our
14-dimensional overlap space, and MMD is the variant Sentinel itself reports as competitive.

\paragraph{Dispersion and OOD.} Cross-sample standard deviation of the executable window;
$k$NN distance of the policy's own observation embedding to a bank built from successful
calibration rollouts --- an embedding monitor in the spirit of FAIL-Detect's post-hoc score
family \citep{xu2025faildetect} (their learned scores are not evaluated here).

\paragraph{Null baselines.} (i) Episode length (replan count): any online alarm on an
early-terminating benchmark competes against ``it has been running long, so it is failing.''
(ii) A \emph{permutation null} per aggregation: per-replan scores are reassigned uniformly
across episodes while preserving each episode's length; the resulting aggregated AUROC
provides a reference under score reassignment at the observed episode lengths. We use it as a
conditional-independence-style \emph{diagnostic}, not an exact test: it assumes per-replan
scores are exchangeable across episodes once lengths are fixed, which temporal structure
within episodes can violate. AUROC excess is relative to the chosen null, not an
additive duration-free component; time-stratification preserves time marginals,
and the prefix protocol fixes decision time (Sec.~\ref{sec:prefix}).

\paragraph{Calibration.} Thresholds use a finite-sample-adjusted empirical quantile of
episode-max scores over successful calibration episodes
\citep{vovk2005conformal,angelopoulos2023conformal}. For a fixed score, exchangeable
calibration and future successes, and the appropriate rank and tie convention,
split conformal controls passive success-conditional false alarms. The OOD bank and
RND training use episodes disjoint from threshold calibration; MMD bandwidth and
RND/ACE normalization still reuse calibration data. We report realized false-deferral
rates and do not claim a blanket finite-sample guarantee for every implemented score.
Small-sample quantile capping and ties also require care (Supplementary~\S B).
Passive-monitoring calibration does not automatically transfer after intervention.
All deferral metrics are retrospective, on logged, unintervened rollouts; no fallback
is executed.

\section{Experimental Setup}
Benchmarks: Push-T \citep{florence2022ibc,chi2023diffusion} with LeRobot diffusion policies
(three \emph{strong} seeds, 52--64\% success: the published checkpoint plus two self-trained
with the identical recipe, 200k steps); robomimic Square-ph \citep{mandlekar2021robomimic}
with diffusion policies trained on the 200-demonstration image dataset (two seeds; 25\% and
16\% success --- our no-EMA reproduction sits below the original implementation, which we
use deliberately); and robomimic Can-ph, identical recipe (one seed, 80.3\% success ---
a \emph{strong} regime on a second task). Low competence is studied as
a \emph{controlled variable} rather than an
accident: the weak Push-T variant ablates a single training factor --- random-crop
augmentation --- from the strong recipe (same data, architecture, and steps); a
mid-training checkpoint (60k steps, 24\%) separates undertraining from that ablation;
and the two Square seeds provide a cross-task replication of the weak regime.
300 episodes per seed; episode-level 50/50 calibration/test split (calibration uses only
successful episodes); bootstrap 95\% CIs; 3-seed cells reported as mean$\pm$s.d.; single
GPU. Our harness reproduces the published Push-T success rate ($\approx$64\%), validating
the evaluation stack. The development seed (published checkpoint) was used to design
signals; the remaining runs were untouched during signal design, with conformal targets
$\alpha$ fixed in advance. They are held-out runs, not proof of generality: sharing task
family, architecture, and recipe with the dev seed, they establish same-distribution
replication (held-out Push-T averages 0.696 coherence / 0.693 STAC-MMD --- the dev-seed
picture). To control the many signal$\times$aggregation$\times$run comparisons, boundary
coherence (distmin, max-agg) was fixed as the \emph{primary} signal before held-out
analysis; all else is exploratory. One-sided permutation $p$-values (500 shuffles)
accompany every null excess in the supplement; uncorrected across the $\sim$50-cell grid
a few spurious hits are expected, so we claim only excesses that replicate within a
family (MMD on all four degraded Push-T runs, $p{\le}0.01$ each; OOD on both Square
seeds, $p{\le}0.002$). Small differences in the quoted dev baseline (64--65\%) reflect
disjoint evaluation episode sets of one policy. Full details in Supplementary~\S C.

\section{Results}

\begin{figure*}[t]
\centering
\includegraphics[width=0.72\textwidth]{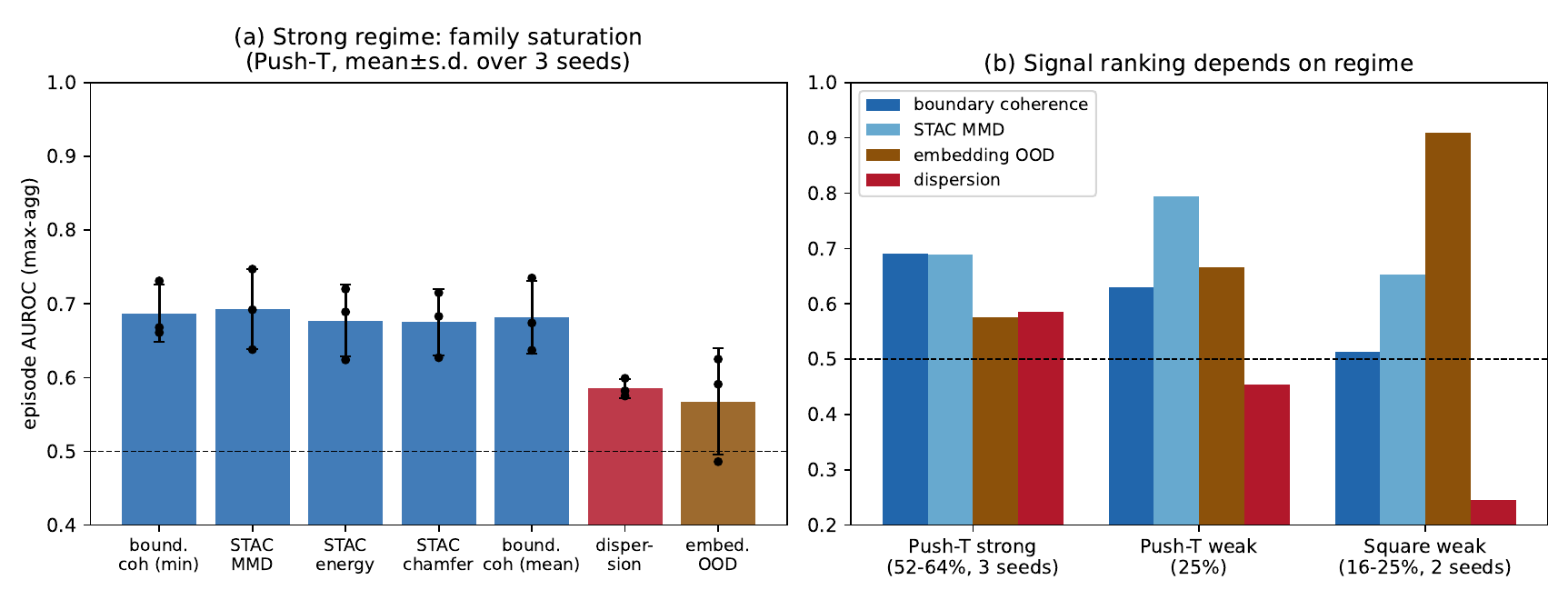}
\caption{\textbf{(a)} Strong regime (Push-T): bars are seed-level means with $\pm$1 s.d.\
whiskers, dots are the three per-seed AUROCs; temporal-coherence statistics cluster
together, dispersion and embedding-OOD sit lower --- all to be read against the
$\approx$0.64 permutation null (Table~\ref{tab:signals}), not against 0.5.
\textbf{(b)} Monitorability is regime-dependent: on weak policies embedding-OOD and
distribution-level STAC surge while dispersion falls below the null. Strong-vs-weak
Push-T is the \emph{within-task controlled} comparison; the Square group is a cross-task
illustration confounding task and quality (Sec.~\ref{sec:regime}).}
\label{fig:main}
\end{figure*}

\begin{figure*}[t]
\centering
\includegraphics[width=0.72\textwidth]{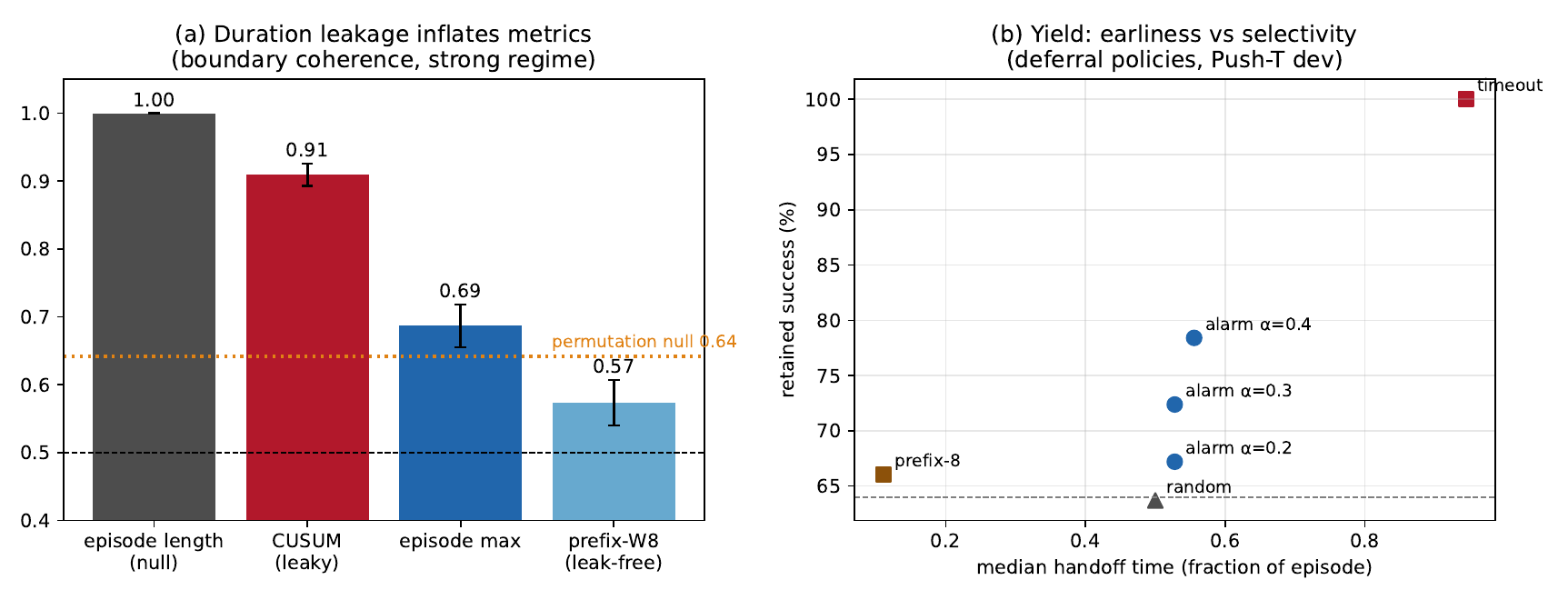}
\caption{\textbf{(a)} Duration leakage inflates rollout-level metrics: the episode-length
null is perfect; CUSUM inherits most of that; even episode-max aggregation sits close to
its permutation null (dotted); the leak-free prefix protocol reveals weak early
predictability (bars: 3-seed means with $\pm$1 s.d.\ whiskers). \textbf{(b)} Deferral policies on the earliness--selectivity plane (Push-T
dev seed): the timeout rule is perfectly selective but fires at the end; the calibrated
alarm occupies the useful middle.}
\label{fig:protocol}
\end{figure*}

\begin{table*}[t]
\centering
\resizebox{\textwidth}{!}{%
\begin{tabular}{lcccc}
\toprule
 & \multicolumn{4}{c}{episode AUROC (max-agg)} \\
signal & Push-T strong & Can strong & Push-T weak & Square weak \\
 & (3 seeds) & (1 seed, 80\% SR) & (3 seeds, 25--29\%) & (2 seeds, 16--25\%) \\
\midrule
Boundary coh.\ (min) & 0.687$\pm$.039 {\footnotesize($+$.04)} & \textbf{0.866} {\footnotesize($+$.12)} & 0.629$\pm$.065 {\footnotesize($+$.01)} & 0.53\,/\,0.40 {\footnotesize($-$.21)} \\
Boundary coh.\ (mean) & 0.682$\pm$.049 & 0.858 & 0.624$\pm$.057 & 0.51\,/\,0.36 \\
STAC (energy) & 0.677$\pm$.049 {\footnotesize($+$.04)} & 0.810 {\footnotesize($+$.07)} & 0.631$\pm$.058 {\footnotesize($+$.01)} & 0.49\,/\,0.32 {\footnotesize($-$.27)} \\
STAC (MMD) & \textbf{0.692$\pm$.054} {\footnotesize($+$.05)} & 0.650 {\footnotesize($-$.09)} & \textbf{0.801$\pm$.050} {\footnotesize($+$.18)} & 0.60\,/\,0.67 {\footnotesize($-$.04)} \\
STAC (Chamfer) & 0.675$\pm$.045 & 0.801 & 0.630$\pm$.063 & 0.49\,/\,0.34 \\
Sample dispersion & 0.585$\pm$.013 {\footnotesize($-$.06)} & 0.456 {\footnotesize($-$.28)} & 0.459$\pm$.090 {\footnotesize($-$.16)} & 0.30\,/\,0.19 {\footnotesize($-$.43)} \\
Embedding OOD ($k$NN) & 0.567$\pm$.072 {\footnotesize($-$.07)} & 0.684 {\footnotesize($-$.06)} & 0.668$\pm$.042 {\footnotesize($+$.05)} & \textbf{0.89\,/\,0.93} {\footnotesize($+$.24)} \\
\midrule
Permutation null (max-agg) & 0.64--0.65 & 0.74 & 0.61--0.63 & 0.66--0.68 \\
Episode length (null) & 1.000 & 0.997 & 1.000 & 1.000 \\
\bottomrule
\end{tabular}}
\caption{Failure detection across policy-quality regimes. 3-seed cells: mean$\pm$s.d.\
(per-seed values and bootstrap CIs in Supplementary~\S D); 2-seed cells: both values.
The permutation-null row reassigns per-replan scores across episodes preserving lengths
--- a length-preserving reference for max-aggregation; the length row reports duration-only
discrimination. Parenthetical numbers give null-relative excesses (seed means; computed
for the five signals with per-run nulls), not an additive duration-free component.
Prefix results in Sec.~\ref{sec:prefix} assess prediction at decision time. Per-run permutation $p$-values in
Supplementary~\S D.}
\label{tab:signals}
\end{table*}

\begin{table*}[t]
\centering
\resizebox{\textwidth}{!}{%
\begin{tabular}{lcccc}
\toprule
 & \multicolumn{2}{c}{strong Push-T (dev/A/B)} & \multicolumn{2}{c}{weak (PT-w / Sq-A / Sq-B)} \\
signal family & max & prefix-$W$8 & max & prefix-$W$8 \\
\midrule
Boundary coherence & .67/.73/.66 & .59/.53/.60 & .60/.53/.40 & .54/.58/.65 \\
STAC-MMD & .69/.75/.64 & .58/.51/.51 & .85/.60/.67 & .63/.64/.84 \\
Embedding OOD ($k$NN) & .49/.62/.59 & .48/.60/.57 & .71/.89/.93 & .64/.81/.91 \\
FIPER-style (RND+ACE) & .51/.65/.60 & .48/.62/.53 & .72/.80/.74 & .61/.68/.76 \\
Oracle-label logistic (ActProbe feats.) & .60/.70/.72 & --- & .70/.45/.27 & --- \\
\bottomrule
\end{tabular}}
\caption{Per-run comparison including approximate learned probes (PT-w = first weak Push-T
seed; Sq = Square seeds). For the displayed runs, the label-free learned probe does
not exceed the training-free family under max aggregation; this is not a prefix ceiling
or a bound on the original systems. The oracle-label row is an optimistically biased
diagnostic fit with oracle test labels, not a deployable monitor or a formal upper bound.
Supplementary~\S D provides the archived per-run results.}

\label{tab:learned}
\end{table*}

\begin{table*}[t]
\centering
\resizebox{\textwidth}{!}{%
\begin{tabular}{llccccc}
\toprule
 & & & & mean exec.\ & \multicolumn{2}{c}{EU ($p_{\mathrm{fb}}{=}.6$)} \\
run & policy & cov. & retained & replans & $c_t{=}0$ & $c_t{=}.2$ \\
\midrule
\multirow{4}{*}{PT-strong} & full autonomy & 1.00 & .640 & 26.7 & .640 & .440 \\
 & timeout ($c_t{=}0$ choice) & 0.64 & 1.00 & 26.4 & \textbf{.856} & \textbf{.659} \\
 & alarm $\alpha{=}.3$ & 0.70 & .724 [.64,.81] & 22.1 & .687 & .521 \\
 & combined ($c_t{=}.2$ choice) & 0.64 & 1.00 & 26.4 & \textbf{.856} & \textbf{.659} \\
\midrule
\multirow{4}{*}{Sq-weak-A} & full autonomy & 1.00 & .260 & 42.4 & .260 & .060 \\
 & timeout ($c_t{=}0$ choice) & 0.26 & 1.00 & 38.7 & \textbf{.704} & .521 \\
 & alarm $\alpha{=}.3$ & 0.313 & .681 [.54,.81] & 21.6 & .625 & .523 \\
 & combined ($c_t{=}.2$ choice) & 0.193 & 1.00 & 16.5 & .677 & \textbf{.600} \\
\bottomrule
\end{tabular}}
\caption{Decision-use utility with an execution-cost term:
$\mathrm{EU}=\mathrm{ret}\cdot\mathrm{cov}+p_{\mathrm{fb}}(1{-}\mathrm{cov})
-c_t\,\mathbb{E}[\text{executed replans}]/R_{\mathrm{ref}}$, where $c_t$ is the cost of
one reference episode of execution in units of one success, and $R_{\mathrm{ref}}$
is the full-autonomy mean executed replans on the same test split.
Fallback success is assumed constant across states and intervention times:
this is a scenario analysis, not realized closed-loop utility. Each row holds its policy
fixed across costs: timeout is selected at $c_t=0$, combined at $c_t=.2$, and the alarm
uses $\alpha=.3$. The maximizing choices are retrospective on the test split.
Utility is calculated before display rounding. Supplementary~\S G
instead reoptimizes each family at each cost. At $p_{\mathrm{fb}}=.6,c_t=.2$, Square's
combined rule reaches .600 versus .564 for the reoptimized timeout; the displayed
strong Push-T combined rule equals timeout. Other grid settings can give small
combined-rule gains on strong Push-T. Brackets: bootstrap 95\% CIs on retained success.}
\label{tab:utility}
\end{table*}

\subsection{Duration leakage and the prefix-conditional protocol}
\label{sec:prefix}
The null length detector achieves AUROC $\ge$0.997 on all ten runs; CUSUM aggregation of every
signal --- even inverted dispersion --- reaches 0.77--1.0; and the permutation null shows
max-aggregated reassigned scores reach AUROC 0.61--0.74 at the observed lengths (Fig.~\ref{fig:protocol}a). To be
precise about which prior-work metrics this touches: calibrated FPR guarantees on successful
rollouts are not invalidated by duration confounding alone; rollout-level AUROC of
cumulative scores is strongly affected. Failure TPR can increase through additional
crossing opportunities. This critique does not by itself invalidate online detection-time
metrics or otherwise valid success-conditional FPR guarantees.

Two duration quantities differ:
\emph{final} episode length is outcome-determined and unavailable at decision time, while
\emph{elapsed} runtime is a legitimate online signal. The prefix protocol conditions on
elapsed time, so prefix AUROC measures the alarm's value \emph{beyond knowing the episode
has run this long}; the online utility of duration-aware policies is separate
(Sec.~\ref{sec:yield}). Under this protocol, boundary-coherence AUROC at $W{=}8$ on strong Push-T is
0.590/0.527/0.603 (mean 0.574); STAC-MMD is 0.576/0.513/0.511. Strong Can coherence
is 0.578 at $W{=}8$ but reaches 0.687 at $W{=}10$ and 0.739 [0.642,0.823] at $W{=}12$.
Some Push-T $W{=}6$ estimates also exceed 0.62; there is no universal 0.62 ceiling across
tested horizons. Eligible survivor populations change with $W$, so the sweep does not
isolate a causal effect of elapsed time. Prefix AUROC is threshold-free but depends on
the tested score and aggregation; it does not bound other sequential detectors.
It predicts eventual outcome rather than independently annotated failure onset.
Sequential testing and quickest-change detection instead optimize stopping rules under
error or false-alarm constraints \citep{wald1945sequential,page1954continuous,shiryaev1963optimum}.
Our threshold-free prefix AUROC assesses the tested score and aggregation, not an
optimal stopping policy; weak $W{=}8$ discrimination cannot be attributed to its alarm
threshold alone. Intervention also requires a state- and time-dependent value of waiting
versus yielding. Without onset or recoverability annotations, we cannot measure
onset-relative delay or infer an optimal intervention time. The utility analysis below
illustrates this distinction under explicit assumptions.

The still-running population at time $W$ is the population a deployed monitor faces when it
must decide; its failure base rate rises mildly with $W$ (36\%$\to$38\% on the dev seed;
Supplementary~\S D), so we report AUROC with eligible populations. This is a decision-time estimand,
not a formal lower bound on every detector's eventual performance. Under the prefix protocol,
0.5 \emph{is} again the correct chance reference (a within-time-slot shuffle of the
fixed-$W$ population is exactly chance); and length-matched evaluation is no
alternative, since failures pin at the horizon and the class-conditional length
distributions have little overlap. Conditioning on elapsed time supplies a suitable
decision-time estimand here. A decomposition confirms
the drop is truncated information, not population shift: full-episode-max on the same
survivors is unchanged (0.67 vs.\ 0.67 for coherence on dev; 0.89 for OOD on Square)
while the prefix score falls. A still stricter \emph{time-stratified}
permutation null (shuffling scores within each replan index) shows sensitivity to the
reference: late time slots hold almost only failures, so this null approaches the
length-only AUROC (up to 0.98 on Square). Every tested max-aggregated signal has
excess at most $+0.10$ against this reference, including Can coherence. Neither null
provides an additive duration-free decomposition. Finally, \emph{fixed-horizon} and \emph{absorbing} sanity checks (success
termination disabled or the robot frozen after success; dev seed) remove the duration
confound by construction but query the policy out-of-distribution post-success, pushing
coherence below 0.5 --- supporting evidence only (Supplementary~\S E). Taken together, these controls show why retrospective rollout discrimination must be
separated from information available at a fixed decision time. Prefix evaluation is
primary for prospective prediction; rollout metrics remain descriptive. Full horizon
sweeps with CIs appear in Supplementary~\S D and controls in Supplementary~\S E.

\subsection{Strong Push-T: little signal above the null}
\label{sec:results-signals}
Table~\ref{tab:signals} and Fig.~\ref{fig:main}a: across three training seeds (52--64\%
success), the temporal-coherence statistics cluster tightly --- boundary coherence
\aurocBcoh{}, STAC-MMD \aurocStac{}, every per-seed difference within the seed-to-seed
spread. This answers Q1: \emph{anchoring the monitor to the executing plan does not help
within this family} --- the execution-anchored baseline shows no consistent advantage over STAC.
More importantly, the permutation null (Table~\ref{tab:signals}) shows that
the reassigned-score max statistic reaches 0.64--0.65 on these episode-length
distributions. The null-relative excess of the entire family is only $+0.00$--$0.11$ and varies by seed
($+0.02/+0.10/+0.02$ for boundary coherence). Read together with the preceding prefix evaluation,
the tested strong Push-T rollout statistics lie close to the selected permutation
reference, while their $W{=}8$ scores have limited decision-time discrimination. Dispersion (\aurocDisp) and
embedding-OOD (\aurocOod) sit \emph{below} the permutation null. The $K$-ablation is flat on
all three seeds (e.g., 0.729/0.730/0.732/0.731 for $K{=}2/4/8/16$ on held-out seed A) ---
so the sampling budget does not limit detection and a deployed monitor could run at
$K{=}2$ (the flatness may partly reflect estimator saturation; overhead in
Supplementary~\S C). Fusing coherence with OOD does not help in this regime.
\paragraph{A strong policy on a second task.} The strong-Can run (80.3\% success) breaks
the pattern instructively: boundary coherence reaches max-agg 0.866 [0.80, 0.92] against
a permutation null of 0.74 --- a null-relative $+0.12$ excess (time-stratified null leaves
$+0.04$); STAC-energy $+0.07$; MMD, dispersion, and OOD at or below null. Rollout discrimination
therefore varies across these strong-policy tasks (Sec.~\ref{sec:regime}). Earliness
differs from rollout discrimination: Can coherence is 0.578 at $W{=}8$, rising to
0.687 at $W{=}10$ and 0.739 at $W{=}12$ (Supplementary~\S D).
\paragraph{Approximate signal-family baselines.} For a diagnostic comparison with training-free statistics, we built two approximate
learned probes from
the same logged data. A \emph{FIPER-style} monitor \citep{fiper2025} (RND on
calibration-success embeddings + action-chunk entropy, conformally combined) is the
label-free probe whose max-aggregated AUROC is 0.51--0.65 on the three strong Push-T
runs and 0.72--0.80 on the three weak runs displayed in Table~\ref{tab:learned}.
These max-aggregation comparisons do not establish a prefix ceiling.
An \emph{oracle-label logistic diagnostic} on ActProbe's feature set \citep{actprobe2026} (overlap MSE, chunk magnitude) reaches only 0.27--0.72
(a diagnostic with oracle failure labels, 5-fold CV on the test split ---
optimistically biased, not a deployable monitor), and 0.27--0.45 on Square; this favors observation-space OOD over these particular
action-space probes, without ruling out other learned representations.
Table~\ref{tab:learned} summarizes per run. These are \emph{approximate, diagnostic}
probes built from logged quantities --- not the authors' architectures, windowing, or
training recipes --- so they describe these implementations and provide no general bound on the signal
families or conclusions about the original systems (differences itemized in
Supplementary~\S F; full per-seed tables in Supplementary~\S D).

\subsection{Monitorability is regime-dependent}
\label{sec:regime}
Six degraded runs now cover the low-competence regime: three Push-T seeds obtained by a
\emph{controlled ablation} of a single training factor (random-crop augmentation)
from the strong recipe (25/25/29\% success), one undertrained mid-training checkpoint
(24\%), and two Square seeds (25/16\%). Within-task
(the controlled comparison), the robust change is \emph{distributional}: STAC-MMD reaches
$0.801\pm0.050$ with a null-relative excess of $+0.13$--$+0.24$ on \emph{every} weak
Push-T seed, the only within-task statistic consistently statistically significantly above its permutation null,
while dispersion falls below the null on all three (excess $-0.07$ to $-0.24$) and
embedding-OOD is marginal there (excess $+0.01$--$+0.10$). Cross-task, on Square,
embedding-OOD dominates (0.89/0.93; excess $+0.21$--$+0.26$) and is the only signal with
strong \emph{leak-free early} value on both Square seeds (prefix-$W{=}8$ 0.81/0.91;
STAC-MMD reaches 0.84 on seed B but only 0.64 on seed A; weak Push-T OOD prefix is
0.44--0.64, so the earliness claim is Square-specific). Square also exhibits an
instructive \emph{inversion}: several signals show prefix AUROC \emph{above} the
full-episode max (coherence on seed B: 0.65 vs.\ 0.40), meaning late-episode scores flip
sign as a failing policy grows \emph{more} self-consistent while stuck in a wrong mode.
This illustrates instability of rollout-max aggregation and dispersion's 0.19--0.30
(inverted discrimination rather than an absence of association), and motivates a rule we follow throughout: signal directions were
fixed a priori on the dev seed, never flipped per run. Signal profiles vary across
same-success-rate seeds --- coherence retains prefix signal on one weak seed (0.68) but not
the others (0.54/0.57) --- which motivates the descriptive failure-composition analysis below.
The strong-Can run sharpens the thesis: coherence exceeds the chosen null on Can ($+0.12$)
with smaller null-relative excesses on strong Push-T, and MMD --- the winner on weak Push-T --- falls \emph{below} its null
on Can. A fourth degraded run separates weakness from the ablation that induced it: a
mid-training checkpoint of the strong recipe (60k steps, 24\% success --- weak by
\emph{undertraining}, with augmentation intact) reproduces the weak-regime signature in
full (MMD excess $+0.21$, permutation $p{=}0.002$; dispersion $-0.17$; OOD $+0.14$,
$p{=}0.002$), showing that the observed pattern is not confined to the crop ablation. This association
does not isolate low competence as its cause. Neither policy quality alone nor a single
best signal summarizes the observed regimes.

Two scoping notes. First, the primary evidence for the regime effect is the
\emph{within-task controlled comparison} (three strong vs.\ three crop-ablated Push-T
seeds: same task, data, architecture, and steps); the Square runs replicate the weak-regime
pattern across tasks but confound task and quality, and we lack a strong Square policy (our
no-EMA reproduction gap; the Can run gives the strong regime its cross-task data point
instead) --- we treat cross-task runs as consistency checks, not independent proof.
Second, an automatic \emph{failure taxonomy} groups failures by heuristic trajectory
properties: near-miss uses maximum normalized coverage $\ge0.8$, stalled uses
bottom-quartile late motion, and oscillating uses top-quartile mean coherence. Quartiles
are computed separately within each run among failures, rather than fixing numerical
thresholds on the development seed. Strong Push-T contains many near-misses (39--54 of
roughly 60 failures per seed), with per-type discrimination 0.48--0.74, and fewer
oscillating failures (5--8), with coherence AUROC 0.77--0.92. STAC-MMD separates stalled
failures at 0.75--0.94 in both regimes. Because oscillation is defined using coherence,
its coherence detectability is partly circular; the labels do not independently establish
a mechanism. Author inspection agreed with 17/20 heuristic labels, but was neither blinded
nor independent ground-truth annotation (Supplementary~\S I).

The reweighting identity $\mathrm{AUROC}=\sum_t w_t\,\mathrm{AUROC}_t$ holds under these
labels. Holding per-type AUROCs fixed and swapping observed failure mixes (strong Push-T:
about 77\% near-miss; degraded runs: 26\%) accounts descriptively for 109\% of the coherence gap, 40\% of the MMD gap,
and 19\% of the OOD gap (rounded values in Supplementary~\S I). It does not demonstrate that failure composition
causes regime-dependent monitorability: independent labels and taxonomy sensitivity were
not evaluated, and policy competence, representation, state distribution and task can
change together. Duration controls, prefix results and paired recovery estimates do not
depend on this taxonomy.

\subsection{What the alarm buys: yield early; naive re-sampling shows no detectable benefit}
\label{sec:yield}
\paragraph{Yielding: the earliness--selectivity frontier.} A deferral policy must be judged
on \emph{both} what it keeps and \emph{when} it hands off (Fig.~\ref{fig:protocol}b) ---
the earliness--accuracy trade-off long studied in early time-series
classification \citep{xing2012early}, instantiated for episodic deferral. Throughout,
\emph{retained success} means the success rate among the episodes the policy keeps
(so full autonomy retains exactly the baseline success rate), not the fraction of
successes retained. Given the
permutation-null result, we frame the alarm's value honestly: part of its selectivity
\emph{is} duration information, so the right comparison is against duration-only policies.
A timeout rule (``defer if still running at step $T_0$'') is a near-perfect post-hoc
classifier: sweeping all thresholds $T_0$ traces a frontier that \emph{dominates the alarm
on retained success alone} (frontier data in Supplementary~\S G). We show this rather
than hide it.
The timeout's weakness is entirely in \emph{when} it fires: at a median
94--97\% of the episode, saving 1--2 replans per deferred failure. A prefix-only rule
(defer at the first crossing within 8 replans) is maximally early (median handoff at the
11\% mark) but barely selective. Random deferral achieves nothing. Timeout and alarm are
complementary, not exclusive: a training-free rule deferring on alarm-crossing \emph{or}
timeout is compared with timeout allowing coverage to differ by up to 8pp and retained
success to be no more than 3pp lower. These comparisons report earlier handoff by
0.03--0.20 of the episode on strong Push-T and 0.2--0.8 on OOD-monitorable weak regimes
(Supplementary~\S G). They do not establish a gain at exactly equal coverage or that the
state remains recoverable.

The calibrated running
alarm is the only single-signal policy in the useful middle, a \emph{better-timed
timeout}: at the
$\alpha{=}0.3$ dev operating point (fixed before the held-out runs were analyzed) it
defers at coverage 0.70 [bootstrap 95\% CI 0.63--0.77] with realized false-deferral 0.21
[0.13--0.29], retained success 72.4\% [63.7--80.6] (a paired-bootstrap lift over full
autonomy of $+8.4$pp [$+3.2$, $+13.9$]), median handoff at the 53\% mark,
and 17 replans saved per deferred failure. This replicates on both held-out seeds
($\alpha{=}0.3$--$0.4$: retained 68--74\% from 56\% on seed A, 65--70\% from 58\% on
seed B on the same test splits; all lift CIs exclude zero) --- and, consistent with its higher rollout coherence AUROC, most
strongly on Can: retained 92.8\% [87.2--97.1] from its test-split baseline of 78.7\% at coverage 0.65, with the
earliest handoff of any strong run (19\% of the episode; 36 replans saved). Per-point
CIs for all runs and $\alpha$ are in the released \texttt{deferral\_ci.json}.
In the reported calibration-size sweep, realized false-deferral is conservative,
including at $\sim$20 successful episodes (Supplementary~\S G).
\paragraph{Utility: earliness must be priced.} A utility model without a time term
quietly ranks the timeout above every alarm: late deferral keeps only
already-terminated successes (retained 1.0), so at zero execution cost the timeout's
$\mathrm{EU}$ dominates (Table~\ref{tab:utility}: 0.856 vs.\ 0.687 on the dev seed at
$p_{\mathrm{fb}}{=}0.6$). We therefore charge for execution: $c_t$ prices one reference
episode of robot time in units of one success (wall-clock, energy, wear, a blocked
workcell). The findings then line up with the detection results. At $p_{\mathrm{fb}}=.6,c_t=.2$ on Square seed A, the reoptimized combined rule reaches
utility .600 versus .564 for pure timeout; the fixed zero-cost timeout displayed in
Table~\ref{tab:utility} instead gives .521. Those fixed Square rows execute 38.7 versus
16.5 replans (about 2.3$\times$ fewer) at retained success 1.0 and different coverage.
On the .005-step cost scan, the alarm alone first reaches or exceeds the reoptimized
timeout at $c_t=.235/.145$ on Square A/B for $p_{\mathrm{fb}}=.6$
(Supplementary~\S G). On strong Push-T, the pure alarm has no such crossing in the
evaluated scan ($0\le c_t\le1$). The combined rule
matches timeout in the displayed $p_{\mathrm{fb}}=.6,c_t=.2$ comparison, but gives
small gains at some other grid settings (e.g., $+.009/+.006/+.007$ across the three
seeds at $c_t=.5$). These comparisons depend on the rule and utility assumptions.
No fallback is executed; $p_{\mathrm{fb}}$ is assumed constant across handoff states and
times. These are scenario-dependent utility projections, not observed closed-loop success.
Coverage, retained success and crossing time do not require this fallback assumption. Full
$p_{\mathrm{fb}}\times c_t$ grids for the seven analyzed runs are in Supplementary~\S G.
Consistent with the degraded-regime signal rankings (Sec.~\ref{sec:regime}), OOD-based
deferral dominates, lifting retained success from test-split baselines of 25--27\% to 33--40\% across the three
weak Push-T seeds (best per-seed operating points, coverage 0.42--0.57), from 26\% to 46\% at 53\% coverage --- 68\% at 31\% --- on Square
seed A, and from 14.7\% to 44--50\% (Square seed B, coverage 0.23--0.32); realized
false-deferral tracks the conformal target within small-calibration noise
(small success-only calibration sets; Supplementary~\S G). The lowest-coverage
weak-regime points defer up to 77\% of episodes,
sensible only where fallback capacity is plentiful (an operator supervising a fleet);
the utility model above prices exactly this trade.
\paragraph{Naive re-sampling repair: no statistically detectable benefit.} Alarm-triggered
\emph{training-free re-sampling} recovery (execute the cluster medoid most coherent with
the committed plan, or the consensus medoid; pseudocode in Supplementary~\S H) shows no
detectable effect on success anywhere we tested it. Our
highest-power test, the main confirmatory condition ($p_{90}$ gate, coherent-mode
recovery; fixed after the exploratory $n{=}150$ sweeps, before data collection; paired
via common seeds and shared sampling streams up to first intervention), is almost
exactly null at every scale: the initial $n{=}500$ gives $+0.2$pp (95 helped vs.\ 94
hurt); a revision-time extension (1{,}500 further paired episodes, disjoint seeds, gate
threshold \emph{frozen} at the $n{=}500$ value, condition unchanged) independently gives
$+0.3$pp (282 vs.\ 278); pooled ($n{=}2000$): $+0.25$pp, \emph{377 helped vs.\ 372 hurt}, McNemar $p{=}0.88$,
95\% CI $[-2.4,+2.9]$pp. The interval half-width is approximately 2.7pp; this is not a
power-based minimum detectable effect.

Robustness sweeps agree: six threshold$\times$variant
conditions at $n{=}150$ span $-3.3$ to $+6.0$pp (all $p{>}0.1$; the best case did not
survive replication), and a 25\%-success base and robomimic Square center on zero
($+0.5$pp; $+0.7$/$+1.3$pp, $p{\ge}0.77$). Because coherence is near-null on Square while OOD is informative there
(Sec.~\ref{sec:regime}), we also ran Square repair \emph{gated on embedding-OOD}, the
fair test by the paper's own logic. Neither tested OOD-gated variant has a statistically
detectable success effect (discordant counts in Supplementary~\S H). The gate re-fires
in 92--100\% of intervened episodes, at about 20 firings each. This describes persistent
trigger conditions, without separating missing guidance from late triggering or
irrecoverable states. We report the estimate and uncertainty without claiming equivalence
or a general limit on recovery. The $n{=}150$ sweeps reuse episodes, and their most
favorable condition was not reproduced in either larger collection.
Supplementary~\S H lists all discordant counts and confidence intervals.

Recoveries that fight the policy (hold/extend) cascade, the trigger re-firing against a
plan the policy keeps rejecting; and the passive conformal guarantee does not automatically transfer once the
alarm intervenes (Sec.~\ref{sec:method}).
Dense independent replanning --- the limit of always-acting --- collapses Push-T success
from 65.3\% (that comparison's episode set) to 28--35\% (temporal ensembling 41--43\%; a
consensus-anchored dense selector 31\%), showing a degradation compatible with mode switching, without independently
isolating its cause. A
\emph{BID-inspired} backward+forward selection (weak references from the same run's 100k
checkpoint) improves over naive per-step replanning only marginally (7.3\% vs.\ 5.3\%,
against a 52.3\% receding baseline; Supplementary~\S F); these numbers do not evaluate
full BID \citep{liu2024bid}, showing only that where dense replanning is catastrophic,
selection does not fix it. Scope: this negative result concerns
naive, training-free, re-sampling-family recovery gated on consistency alarms; learned
recovery, retrial strategies, and guided steering
\citep{du2024toerr,dynaguide2025,itps2025,armada2025} are complementary directions it does
not address.

\section{Discussion and Limitations}
This is a \emph{DP-scale empirical audit}: simulation-only, quasi-static
manipulation, frozen diffusion policies, and the training-free monitor family. VLA-scale
models, learned monitors, learned recovery or steering, and dynamic tasks are out of
scope --- each could change the observed discrimination, and porting this audit protocol
(nulls included) to them is the natural next step. Two open problems fall out of the
audit. First, \emph{near-miss monitorability}: whether learned monitors beat duration on
the in-distribution indecision failures that dominate strong Push-T is, \emph{after}
duration-aware evaluation, to our knowledge unmeasured.
Second, \emph{intervention-time calibration}: passive conformal guarantees do not automatically apply after the alarm
acts; calibration in intervention loops requires additional analysis. The
empirical pattern suggests a tentative recipe (monitor at $K{=}2$, $+3.5\%$ wall-clock;
OOD if the policy is degraded, coherence otherwise; calibrate on a few dozen successes;
yield early) --- an observation, not a validated rule.

\bibliography{references}

\clearpage
\appendix
\setcounter{section}{0}
\renewcommand{\thesection}{\Alph{section}}
\setcounter{table}{0}
\renewcommand{\thetable}{S\arabic{table}}
\setcounter{figure}{0}
\renewcommand{\thefigure}{S\arabic{figure}}
\begin{center}\Large Supplementary Material\end{center}
\section{Supplement Roadmap}
\label{supp:sec:roadmap}
Each main-paper claim maps to the evidence below.
\begin{table}[h]
\centering\small
\begin{tabular}{p{0.66\columnwidth}p{0.24\columnwidth}}
\toprule
main claim & supplement \\
\midrule
Duration confounding inflates rollout metrics & \S\ref{supp:sec:protocol}, \S\ref{supp:sec:leakage} \\
Strong Push-T: limited null-relative excess & \S\ref{supp:sec:fulldet}, \S\ref{supp:sec:taxonomy} \\
Weak regimes expose signal; family changes by setting & \S\ref{supp:sec:fulldet} \\
Approximate learned probes: implementation-specific diagnostics & \S\ref{supp:sec:fidelity} \\
Yield: calibrated deferral useful; alarm aids time-aware detector & \S\ref{supp:sec:yield} \\
Naive re-sampling repair: no detectable effect & \S\ref{supp:sec:repair} \\
Failure taxonomy (descriptive) & \S\ref{supp:sec:taxonomy} \\
Reproducibility & \S\ref{supp:sec:repro} \\
\bottomrule
\end{tabular}
\caption{Roadmap from main-paper claims to supplementary evidence.}
\end{table}

\section{Protocol and Metric Definitions}
\label{supp:sec:protocol}
Let an episode produce replan-indexed scores $s_1,\dots,s_T$ ($T$ varies unless stated) and
outcome $y\in\{\text{success},\text{failure}\}$.
\paragraph{Aggregations.} \emph{Episode-max}: $\max_t s_t$. \emph{Mean}: $\frac1T\sum_t
s_t$. \emph{CUSUM}: $\sum_t s_t$ (Sentinel's rollout statistic).
\paragraph{Episode-length null.} Score $=T$. On early-terminating benchmarks this attains
AUROC at least 0.997 (1.0 on Push-T and Square; 0.997 on Can), showing how strongly
final duration separates outcomes in these benchmarks.
\paragraph{Length-preserving permutation null.} Pool all per-replan scores across test
episodes; reassign them uniformly at random to episodes preserving each episode's length;
recompute the aggregated AUROC; repeat 500$\times$. Reported as mean and $[2.5\%,97.5\%]$
band. This diagnostic preserves observation counts; it is not an additive decomposition
of AUROC into duration and score-content components.
\paragraph{Time-stratified permutation null.} As above, but scores are shuffled only among
episodes \emph{within the same replan index}, preserving both lengths and per-time
marginals. Because late time slots are occupied almost exclusively by failures, this null
approaches the length-only AUROC. Comparing these references demonstrates null sensitivity,
not an additive decomposition (main paper's prefix-evaluation section).
\paragraph{Fixed-horizon and absorbing controls (sanity checks).} Fixed-horizon: success
termination disabled; every episode runs 300 steps; the policy keeps acting after success.
\emph{Absorbing} variant: after first success the robot holds its position (physical
freeze), preventing further physical evolution of the solved scene. The policy is still
queried after success, so its scores can remain out of distribution. Both remove duration confounding by construction, but querying the policy after
success is itself out-of-distribution (demonstrations end at success), so we run them on
the Push-T dev seed only and treat them as sanity checks, not primary evidence;
\S\ref{supp:sec:leakage} reports both.
\paragraph{Prefix-conditional protocol (primary).} At decision replan $W$: among episodes
with $\ge W$ replans (the population a deployed monitor faces at time $W$), predict the
eventual outcome from $\max_{t\le W}s_t$. Reported for $W\in\{4,6,8,10,12\}$.
\paragraph{Deferral metrics.} Threshold $\tau$ = finite-sample-corrected
$(1{-}\alpha)$-quantile~\citep{vovk2005conformal,angelopoulos2023conformal} of
episode-max scores over successful calibration episodes
($\lceil (n{+}1)(1{-}\alpha)\rceil/n$ empirical quantile). Online semantics: defer at first
crossing. Reported: coverage (kept fraction), retained success, realized false-deferral
(crossings among would-succeed episodes), deferred-failure recall, median handoff time
(fraction of episode at first crossing among deferred failures), replans saved, and
expected utility $\mathrm{EU}=\text{retained}\cdot\text{cov} +
(p_{\mathrm{fb}}-c)\cdot(1-\text{cov})$ for fallback success probability $p_{\mathrm{fb}}$
and cost $c$. All deferral metrics are computed post hoc on logged, unintervened rollouts.
\paragraph{Calibration conditions.} The implementation uses an interpolated empirical
quantile at $q=\min(\lceil(n+1)(1-\alpha)\rceil/n,1)$ and raises an alarm on $s\ge\tau$.
The usual rank argument requires the appropriate order statistic, exchangeable future
successes and a fixed score-fitting procedure. In the extreme small-sample case where
the required rank is $n+1$, the formal construction uses $+\infty$, whereas capping
$q$ at 1 uses the sample maximum. Ties under a $\ge$ crossing also require care.
OOD-bank and RND-training episodes are disjoint from threshold episodes, but MMD
bandwidth and RND/ACE normalization reuse calibration data. Consequently the reported
operating rates are empirical; a blanket guarantee is not asserted for every score.
\paragraph{Paired repair tests.} Baseline and recovery arms share initial seeds and
sampling streams up to the first intervention; effects are assessed by discordant counts
(helped/hurt), McNemar's exact test, a paired normal-approximation 95\% CI on
$\Delta=(\text{helped}-\text{hurt})/n$. The approximate 95\% interval half-width is
$h=1.96\sqrt{\text{helped}+\text{hurt}}/n$ (in proportions), not a power-based
minimum detectable effect.

\paragraph{The audit as a checklist.} The protocol is meant to be adopted, not only
read. For any runtime failure alarm on an episodic benchmark:
\begin{enumerate}\setlength{\itemsep}{1pt}
\item Report the \emph{episode-length null}: if success terminates episodes, length
alone may already be a perfect rollout-level ``detector''.
\item Report the \emph{length-preserving permutation null} for every rollout-level
aggregation you use, with its permutation $p$-value; read scores as excess over this
null, never over 0.5.
\item State signal \emph{directions} a priori (calibration data only); never flip signs
per run after seeing outcomes.
\item Evaluate decisions with the \emph{prefix-conditional (landmarking)} protocol:
predict outcomes at fixed decision replans $W$ among still-running episodes, sweeping
$W$; here 0.5 is again the correct chance reference.
\item For deferral, report coverage, retained success (defined as success rate among
kept episodes), realized false-deferral, and \emph{median handoff time}; compare against
the timeout frontier, and price execution time in any utility comparison.
\item For intervention claims, use paired designs (shared seeds and sampling streams)
and report discordant counts, estimates and confidence intervals.
\end{enumerate}

\section{Experimental Setup Details}
\label{supp:sec:setup}
\paragraph{Policies.} LeRobot~\citep{cadene2024lerobot} Diffusion
Policy~\citep{chi2023diffusion} (ResNet-18 encoder, 1-D U-Net denoiser, DDPM, 100
train/inference steps), horizon $H{=}16$, executed window $L{=}8$, observation history
$n_o{=}2$ (replan interval = 8 control steps; overlap $m{=}7$).
\paragraph{Push-T.} 96$\times$96 RGB + 2-D agent position; 300-step horizon; success =
target coverage $\ge$95\% at any step; fps 10. Strong seeds: the published
\texttt{lerobot/diffusion\_pusht} checkpoint (dev; 64.3\%) plus two self-trained with the
identical recipe (200k steps, batch 64, lr $10^{-4}$ cosine, random-crop 84$\times$84):
52.3\% and 58.0\%. Weak seeds: three runs with random-crop ablated (crop = full frame),
all else identical: 25.3\%, 25.3\%, 29.0\%.
\paragraph{robomimic Square~\citep{mandlekar2021robomimic}.} Square-ph, 200 human
demonstrations, two 84$\times$84 cameras (agentview, wrist) + 9-D proprioception,
OSC-POSE delta actions, control 20\,Hz, 400-step horizon; policies trained 200k steps with 76$\times$76 random crop; two seeds at
25.0\% and 15.7\% success. Our no-EMA LeRobot reproduction sits below the original
implementation's published range; \S\ref{supp:sec:fidelity} documents the attempts and why
Square serves as a weak-regime consistency check only.
\paragraph{Push-T mid-training checkpoint (added in revision).} The 60k-step checkpoint
of the strong recipe (augmentation intact; 24.0\% success over 300 logged episodes)
separates \emph{undertraining} from the crop ablation as a source of weakness: it
reproduces the degraded-regime signature in full (Tables in \S\ref{supp:sec:fulldet}), and
its automatic failure mix is nearly identical to the crop-ablated runs'
(Table~\ref{supp:tab:supp-reweight}).
\paragraph{robomimic Can (added in revision).} Can-ph (PickPlaceCan), identical pipeline
and training recipe to Square (200 demonstrations, same cameras/proprioception/actions,
200k steps, 76$\times$76 crop, seed 1000); one seed at 80.3\% success over the 300
logged episodes --- the study's second-task \emph{strong} regime, added to test whether
strong-regime conclusions are Push-T-specific.
\paragraph{Monitoring.} $K{=}16$ fresh chunks per replan (one batched call; $K$-ablation
flat from $K{=}2$), 300 episodes per run, episode-level 50/50 calibration/test split;
measured wall-clock overhead of the monitoring draw (25 parallel environments, DDPM-100,
median of 30 CUDA-synchronized calls): 954\,ms per replan at $K{=}1$ (plain execution),
987\,ms at $K{=}2$ ($+3.5\%$), 2967\,ms at $K{=}16$ ($3.1\times$; the logging
configuration, not needed for deployment);
calibration uses only successful episodes; the OOD embedding bank and its calibration
quantiles use disjoint halves of the calibration successes. Compute: single H200 GPU;
$\sim$0.5--2 GPU-h per policy training; collections $\sim$0.5 GPU-h per 300 episodes.

\section{Full Per-Seed Detection Results}
\label{supp:sec:fulldet}
Tables~\ref{supp:tab:supp-perseed-strong}--\ref{supp:tab:supp-perseed-square} list every run
$\times$ signal with CIs, CUSUM, prefix-$W$8, and permutation-null excess, grouped by
regime (Push-T strong, Push-T weak, Square weak), including a \emph{TIDE-like}
executed-plan inter-chunk discrepancy signal (distance between consecutive committed
chunks on their overlap, the single-sample analogue of boundary coherence, after
Rewind-IL's TIDE~\citep{rewindil2026}): it behaves like the coherence family (strong regime: max-agg
0.62--0.74 vs.\ null $\approx$0.64; weak Push-T 0.58--0.69; Square 0.36--0.50, below its
null like the other coherence statistics), adding evidence that the family conclusion is
not specific to our min-over-modes variant.

\paragraph{Enlarged-sample robustness check.} The central quantitative claim (strong
Push-T excess $+0.00$--$0.11$) rests on 150-episode test sets with CIs of roughly
$\pm$0.09. As a revision-time robustness check we collected 600 additional episodes per
strong Push-T seed (disjoint environment seeds 300--899, disjoint sampling streams) and
recomputed the coherence-family permutation excess on the merged 900-episode sets
(protocol unchanged; headline tables keep the original collections). The estimates
tighten to excess $+0.03$--$0.09$ with CIs of roughly $\pm$0.05 (boundary coherence:
$+0.065$, $p{=}.008$ / $+0.078$, $p{=}.002$ / $+0.033$, $p{=}.088$ across the three
seeds; energy and MMD similar) --- a real but small increment beyond duration,
consistent with the reported band and leaving the prefix-level conclusion (limited
$W{=}8$ discrimination on strong Push-T) separate from rollout discrimination. Artifact:
\texttt{results/final/excess\_ext.json}.

One anomaly in these tables deserves explicit note: on Square, several signals show
prefix AUROC \emph{above} their full-episode max (e.g.\ coherence on seed B, 0.65 vs.\
0.40) --- late-episode scores invert as a failing policy grows \emph{more}
self-consistent while stuck in a wrong mode. This is additional evidence against
rollout-max aggregation, explains dispersion's below-chance values (inverted, not
uninformative), and motivates the direction rule we follow: signal directions were fixed
a priori on the dev seed and never flipped per run --- a deployed monitor cannot flip
signs after seeing outcomes.

Tables~\ref{supp:tab:supp-prefixw-strong}--\ref{supp:tab:supp-prefixw-square} report the full
survivor-conditioned sweep at $W\in\{4,6,8,10,12\}$; eligible populations appear in
Table~\ref{supp:tab:supp-prefixw-meta}. There is no universal 0.62 ceiling across tasks and
horizons: Can coherence reaches 0.687 at $W{=}10$ and 0.739 [0.642,0.823] at $W{=}12$.
Square embedding-OOD stays within 0.79--0.92 across the reported horizons. The survivor
population changes with $W$. Table~\ref{supp:tab:supp-kablation} reports
$K\in\{2,4,8,16\}$: coherence AUROC differs from $K{=}16$ by at most 0.022 (median
0.01). This supports a low budget for the tested detection statistic, without evaluating
recovery at every $K$.

\section{Duration-Confounding Controls}
\label{supp:sec:leakage}
Table~\ref{supp:tab:supp-leakage} reports the permutation-null and survivor-decomposition
controls on all ten runs. The equal-duration controls below were run on the Push-T dev
seed only and are best read as sanity checks: they confirm the direction of the
permutation-null result but introduce their own distribution shift. The fixed-horizon
control (no success termination) yields max-agg 0.40--0.59 with coherence \emph{below}
0.5, because post-success behavior (states absent from demonstrations) contaminates
success episodes --- consistent with rollout-max instability, but confounded by the
distribution change. The \emph{absorbing} control (robot frozen after success; SR
unchanged at 64.3\%) does not restore rollout metrics either
(Table~\ref{supp:tab:supp-absorbing}): even with the scene frozen, the policy is queried
outside its operating regime (demonstrations end at success), so its self-consistency is
semantically undefined post-success and success episodes still accumulate spurious
scores. We therefore do not rest the duration-confounding claim on these variants; the
primary evidence is the permutation family of nulls (all ten runs) and the
prefix-conditional protocol, which evaluates decisions \emph{during} task execution. The
sanity checks add the observation that equal-duration monitoring of an episodic task is
itself unnatural for execution-anchored monitors.

\section{Baseline Fidelity (Diagnostic Probes)}
\label{supp:sec:fidelity}
None of the following are evaluations of the released systems; they are diagnostic probes
of \emph{signal families} on our logged data. Table~\ref{supp:tab:supp-scope} summarizes, for
every monitor family discussed in the paper, whether it requires training, what labels it
needs, and how it is evaluated here.

\begin{table}[h]
\centering\small
\resizebox{\columnwidth}{!}{%
\begin{tabular}{lccl}
\toprule
monitor & trained? & failure labels? & evaluated here \\
\midrule
STAC / Sentinel action stat.\ & no & no & faithful variant \\
Boundary coherence & no & no & yes (baseline) \\
Sample dispersion & no & no & yes \\
Embedding $k$NN-OOD & no & no & yes \\
TIDE-like inter-chunk & no & no & yes (\S\ref{supp:sec:fulldet}) \\
FIPER (RND + entropy) & yes & success-only & style probe \\
FAIL-Detect learned scores & yes & success-only & no \\
ActProbe classifier & yes & succ.+fail.\ & oracle-label diagnostic \\
SAFE (VLA features) & yes & succ.+fail.\ & no \\
Sentinel VLM detector & --- & --- & no (semantic) \\
\bottomrule
\end{tabular}}
\caption{Monitor families and evaluation status. ``Style probe'' and ``oracle-label diagnostic'' are approximate diagnostic reconstructions from our logged data, not evaluations
of the released systems.}
\label{supp:tab:supp-scope}
\end{table}
\paragraph{STAC (Sentinel)~\citep{agia2024sentinel}.} Original: KL/reverse-KL/MMD between
overlapping fresh action distributions at consecutive steps, CUSUM rollout statistic,
threshold = $(1{-}\delta)$ quantile over successful rollouts. Ours: energy distance, RBF-MMD (median-heuristic
bandwidth from calibration), symmetric Chamfer on the same overlap; max/mean/CUSUM
aggregations; identical conformal calibration. Omitted: sample-based KL ($k$NN density-ratio
estimates are unreliable in our 14-dimensional overlap space); Sentinel's VLM detector
(semantic failures out of scope).
\paragraph{FIPER~\citep{fiper2025}.} Original: RND on their observation representation +
action-chunk entropy, time-window aggregation, dual-threshold rule, conformal calibration. Ours: RND
(2-layer MLP, 64-d output) trained on calibration-success embeddings of the frozen
policy's 132-d conditioning vector; ACE via Kozachenko--Leonenko nearest-neighbor entropy
over the $K{=}16$ logged chunks; combination by max of robust-$z$ under one conformal
threshold. Differences that could matter: their embedding is trained for the purpose; ours
is the policy's own; their windowing may trade earliness differently.
\paragraph{ActProbe~\citep{actprobe2026}.} Original: per-step TCE/ACM into a
task-conditioned LSTM-MLP trained on labeled success/failure rollouts; reports
F1--timeliness Pareto. Ours: identical
features; (i) unsupervised episode-max; (ii) 5-fold logistic diagnostic with oracle test
labels. The oracle-label diagnostic (0.27--0.72) characterizes this implementation; it is not
a formal upper bound on the feature family or their trained system.
\paragraph{BID~\citep{liu2024bid}.} Original: closed-loop candidate selection with
backward coherence + forward contrast against a weaker checkpoint of the same policy;
gains reported on their Push-T reproduction. Ours (BID-inspired): $N{=}8$ strong (final checkpoint) + 4 weak
(100k checkpoint of the same run) full-NFE samples, same selection rule, closed-loop.
Result: 7.3\% vs.\ 5.3\% naive closed-loop vs.\ 52.3\% receding baseline (150 episodes,
held-out seed A). In our setting \emph{any} per-step replanning collapses; this characterizes the tested execution regime, without evaluating full BID.
\paragraph{Strong-Square reproduction attempts.} 200k steps with the original DP crop
recipe (76$\times$76) reaches only 15.7--25.0\%; the original implementation's Square
results rely on exponential-moving-average weights that LeRobot 0.4.4 does not implement.
We therefore use Square only as a weak-regime consistency check and state this in the main
paper.

\section{Yield: Complete Sweeps and Utility}
\label{supp:sec:yield}
\begin{figure*}[!t]
\centering
\includegraphics[width=0.92\textwidth]{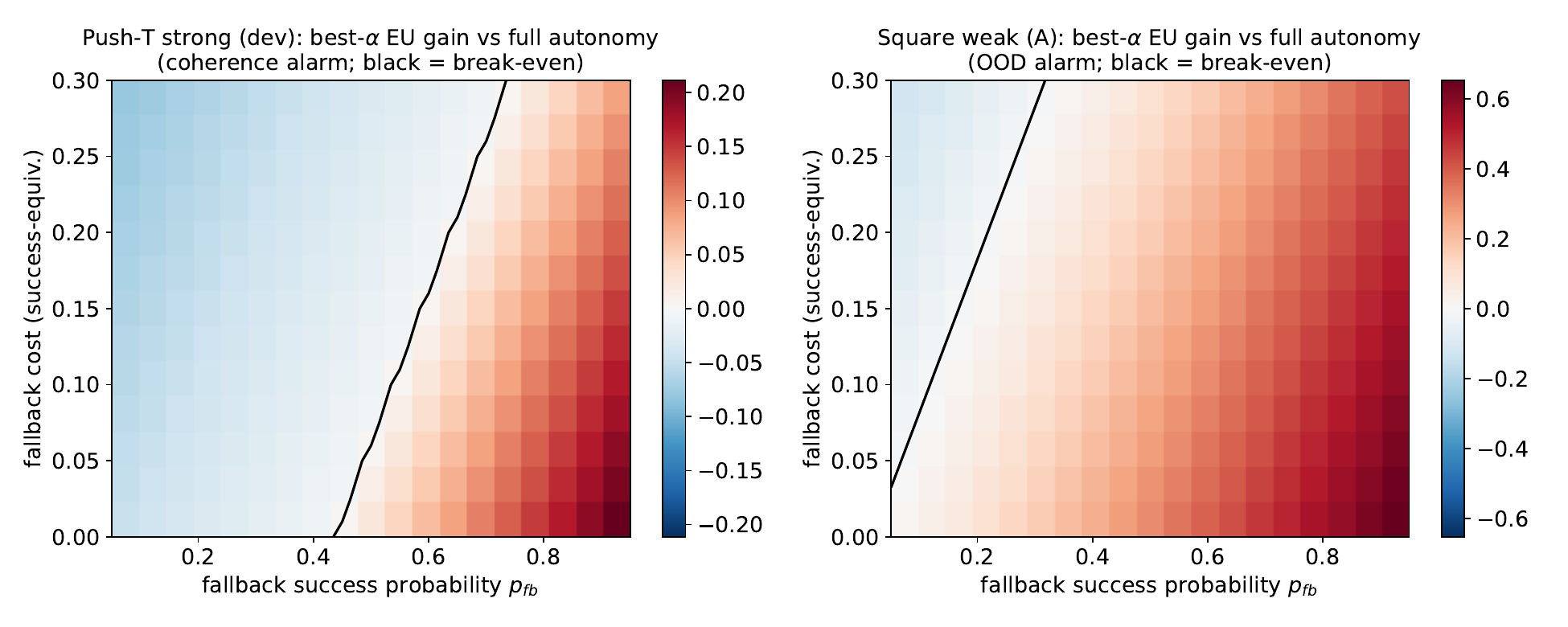}
\caption{Expected-utility gain of calibrated deferral (best $\alpha$ per cell) over full
autonomy, as a function of fallback success probability and cost. Black contour =
break-even.}
\label{supp:fig:supp-heatmap}
\end{figure*}

Table~\ref{supp:tab:supp-yield} gives every conformal-$\alpha$ operating point on all ten
runs; expected utility in the table is at fallback cost $c{=}0$
(Fig.~\ref{supp:fig:supp-heatmap} sweeps the cost). Table~\ref{supp:tab:supp-calrobust} probes the
practical footing of the calibration step: subsampling the success-only calibration set
to as few as 10 episodes leaves the realized false-deferral at or below the nominal
$\alpha{=}0.3$ on every run (an empirical rate observation, not a blanket formal guarantee), at
the cost of higher variance --- with 20 calibration successes the mean false-deferral is
within 0.06 of the full-set value on every run, always on the conservative side.
Figure~\ref{supp:fig:supp-heatmap} maps the expected-utility gain of the best-$\alpha$ alarm
over full autonomy across fallback success probability and fallback cost; the break-even
frontier (black) shows deferral pays whenever the fallback succeeds with probability
$\gtrsim$0.45 (strong Push-T) or $\gtrsim$0.25 (weak Square) at zero cost, with the
required probability rising with cost.

\paragraph{Does alarm history help a time-aware detector?} Elapsed time is a legitimate
online signal (a deployed monitor knows how long the episode has run), so the fair
question is not whether the alarm beats a duration null but whether it improves a
detector that \emph{already} uses time. We compare three training-free online detectors
that defer at the first replan a rule fires: \emph{timeout} (defer once $T_0$ replans
have elapsed), \emph{alarm} (defer once the running-max score crosses a conformal
threshold), and \emph{combined} (defer on either --- a two-parameter rule with no labels
or learning). Table~\ref{supp:tab:supp-timeaware} allows coverage differences of up to 8pp,
and combined-rule retained success no more than 3pp below timeout. It reports median
handoff under these tolerances, not at exactly equal coverage. Two findings. First, timeout's non-degenerate usable coverage is capped near the success rate
(successes end early, so a timeout that keeps most episodes cannot defer the long failing
ones); on the weak 16--25\%-SR runs it is nearly useless above coverage 0.25, and the OOD
alarm is what makes early deferral possible at all. Second, wherever the two overlap the
combined detector is \emph{never later} and hands off earlier by an amount that tracks the
alarm's discriminability: a modest 0.03--0.20 of the episode on strong Push-T (coherence
near its null), 0.15--0.23 on strong Can (higher rollout coherence AUROC), and 0.2--0.8 on the
OOD-monitorable weak regimes. This is the deployment-time counterpart of the prefix
result: the prefix protocol measures the alarm's discriminative value \emph{at a fixed
elapsed time} (its increment over knowing the episode has survived to $W$), and this
online comparison describes earlier action within a duration-aware policy under the
stated tolerances. Neither establishes recoverability lead time: no independent
point-of-no-return labels or executed fallback outcomes are available.

\paragraph{Time-priced utility.} A utility model without a time term ranks the timeout
above every alarm (its late deferral keeps only terminated successes), so earliness must
be priced to mean anything. Table~\ref{supp:tab:supp-utime} evaluates the seven runs with saved time-priced analyses under
$\mathrm{EU}=\mathrm{ret}\cdot\mathrm{cov}+p_{\mathrm{fb}}(1{-}\mathrm{cov})-c_t\,
\mathbb{E}[\text{executed replans}]/R_{\mathrm{ref}}$, where $R_{\mathrm{ref}}$ is the
full-autonomy mean executed replans on the same test split. Fallback success is constant
across states and times by assumption, so this is a scenario analysis. At $c_t{=}0$ the timeout dominates
in the reported zero-execution-cost comparisons. At $p_{\mathrm{fb}}=.6,c_t=.2$,
the reoptimized combined rule exceeds timeout on Square but equals it on strong Push-T.
The pure alarm does not overtake timeout on strong Push-T over the evaluated cost range
$0\le c_t\le1$, whereas the combined rule can have small gains at other grid settings
(e.g., $+.009/+.006/+.007$ at $p_{\mathrm{fb}}=.6,c_t=.5$). Thus rule choice and the
assumed costs matter; the displayed equality is not universal. Main Table~3 holds its
selected policies fixed across costs, while Table~\ref{supp:tab:supp-utime} reoptimizes
each family separately at each cost. Figure~\ref{supp:fig:supp-heatmap} is the $c_t{=}0$ special case of
this model (fallback-cost axis only) and should be read together with
Table~\ref{supp:tab:supp-utime}.

\section{Repair: All Paired Conditions and Uncertainty}
\label{supp:sec:repair}

\paragraph{Intervention procedure (pseudocode level).} At every replan the gate signal
$s_t$ (boundary coherence, distmin) is compared to threshold $\tau$ = the $p_x$-th
percentile of baseline replan-level scores. While $s_t < \tau$ the committed chunk is
executed unchanged. When $s_t \ge \tau$:
\begin{enumerate}\setlength{\itemsep}{0pt}
\item Reuse the $K{=}16$ fresh chunks already drawn for monitoring (one batched call; no
extra sampling).
\item Cluster their executable windows by $k$-means ($k_c{=}\min(3,K)$, 20 iterations,
deterministic seeding) on the flattened $(L{\times}\text{act})$ vectors.
\item Compute each cluster's \emph{medoid} (the member sample closest to the cluster
mean) --- interventions always execute a real sample, never an average.
\item \emph{committed}: execute the medoid of the cluster whose overlap region is closest
(mean $\ell_2$) to the committed continuation of the currently-executing plan;
\emph{consensus}: execute the largest cluster's medoid. In both cases the selected window
\emph{replaces} the remainder of the committed chunk from the current step onward, and
execution then proceeds normally (the next replan re-evaluates the gate; there is no
cooldown).
\end{enumerate}
Both arms of every paired comparison share initial environment seeds and consume
identical sampling streams up to the first intervention, so pre-intervention trajectories
are bitwise identical.

\paragraph{Ablations within the family.} Table~\ref{supp:tab:supp-repair} doubles as the
mode-selection, threshold, and \emph{gate-signal} ablation: \emph{committed} vs.\
\emph{consensus} selection $\times$ gate percentiles $p_{86}/p_{90}/p_{94}$, a
mid-strength policy, a cross-task (Square) replication, and --- following the paper's
own regime logic, since coherence is near-null on Square while OOD is informative there
--- Square conditions gated on embedding-OOD (the online gate uses the same conditioning
embedding and bank-construction split as the offline detector). Every cell is within
noise of zero. Re-fire statistics describe persistent trigger conditions: in the OOD-gated
Square runs, 100\% (committed) and 92\% (consensus) of intervened episodes see the gate
fire again after intervention, at $\sim$20 firings per intervened episode ---
the trigger frequently persists. This does not isolate missing directional guidance
from alarm timing or state recoverability. (Small count differences between repeated runs of a Square condition, e.g.\
11/8 vs.\ 8/8 discordant pairs across two runs of the committed arm, reflect
physics-engine nondeterminism; the reported runs have no statistically detectable effect.) A helped/hurt breakdown \emph{by
failure type} would require trajectory logging inside the intervention runs, which our
repair rollouts do not record --- an instrumentation limitation we note rather than
approximate post hoc. The
sample-count question is addressed by the detection-side $K$-ablation
(Table~\ref{supp:tab:supp-kablation}): the coherence statistic used by the gate is stable from $K{=}2$. This does not establish intervention-side
candidate sufficiency; we did not run a dedicated intervention-time $K$ sweep.

Table~\ref{supp:tab:supp-repair} lists every paired condition with discordant counts, CIs
and interval half-widths. The analysis was not externally preregistered. Design chronology: the $n{=}150$ threshold$\times$variant sweeps were run first and are
\emph{exploratory}; the single \emph{confirmatory} condition (committed, $p_{90}$,
$n{=}500$) was fixed --- signal, gate percentile, recovery variant, and sample size ---
after the sweeps and before its data were collected, and no other $n{=}500$ condition was
run. In revision the condition was extended by 1{,}500 further paired episodes with the
gate threshold frozen at the $n{=}500$ calibration value, disjoint environment seeds
(500--1999) and disjoint sampling streams, and the protocol fixed before collection; the
extension independently reproduces the null ($+0.3$pp; 282 helped / 278 hurt). Pooled
($n{=}2000$): $+0.25$pp, 377/372, 95\% CI $[-2.4,+2.9]$pp, half-width approximately
2.7pp. The CI uses a paired normal approximation. An exact Clopper--Pearson interval on
the discordant split, scaled by the observed discordant fraction, gives $[-2.5,+3.0]$pp;
it conditions on that fraction. Exploratory $n{=}150$ sweeps have interval half-widths
9--11pp and straddle zero; the most favorable condition (+6.0pp) was not reproduced
in either larger collection. These half-widths are not power-based MDEs.
The evidence does not establish equivalence.

\section{Failure Taxonomy: Definitions and Verification}
\label{supp:sec:taxonomy}
\begin{figure*}[p]
\centering
\includegraphics[width=\textwidth]{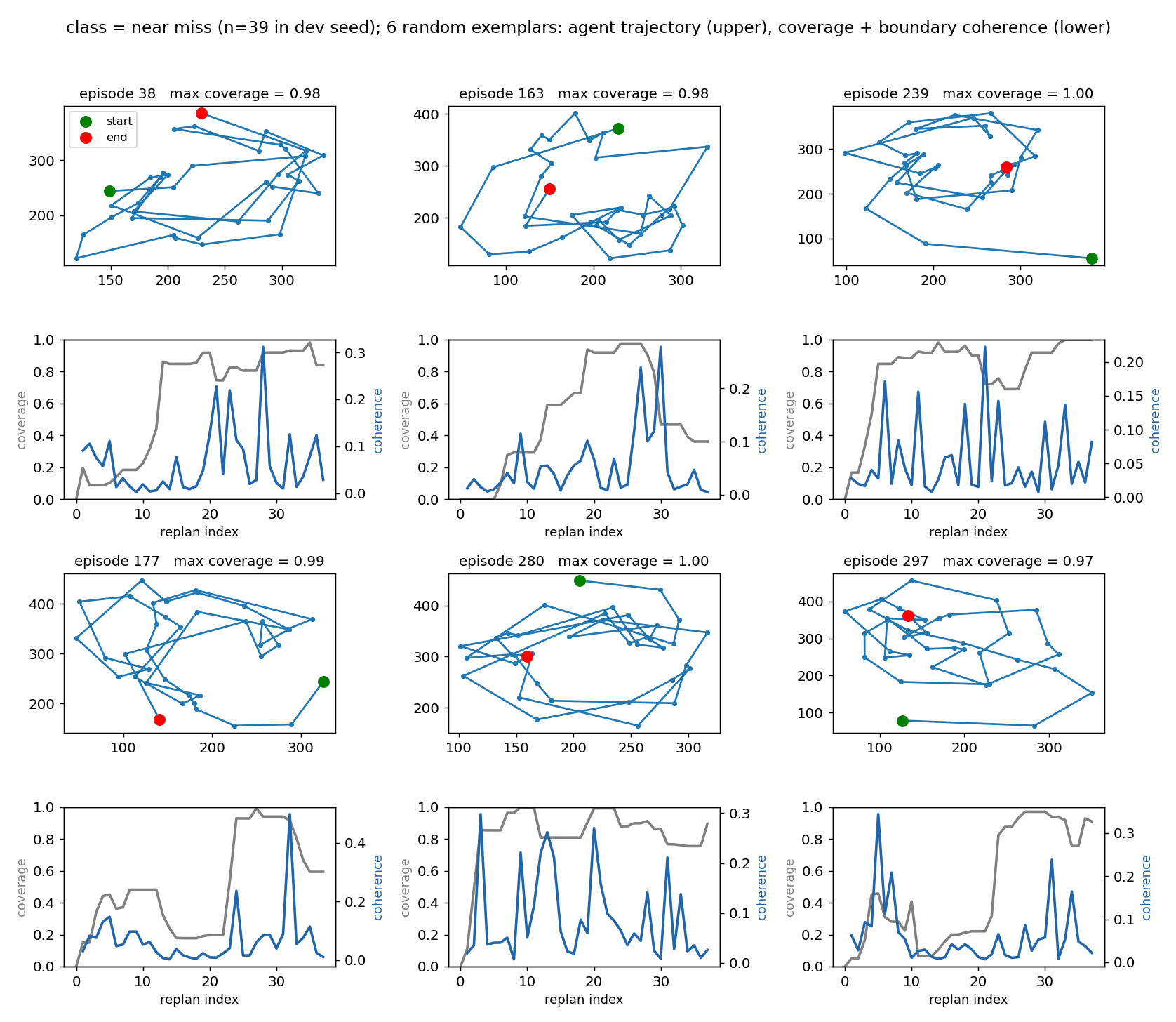}
\caption{Author-inspected \emph{near-miss} exemplars (dev seed). Per exemplar: agent
trajectory (green start, red end; upper panel) and coverage (gray) + boundary coherence
(blue) per replan (lower panel).}
\label{supp:fig:supp-tax-nearmiss}
\end{figure*}

\begin{figure*}[p]
\centering
\includegraphics[width=\textwidth]{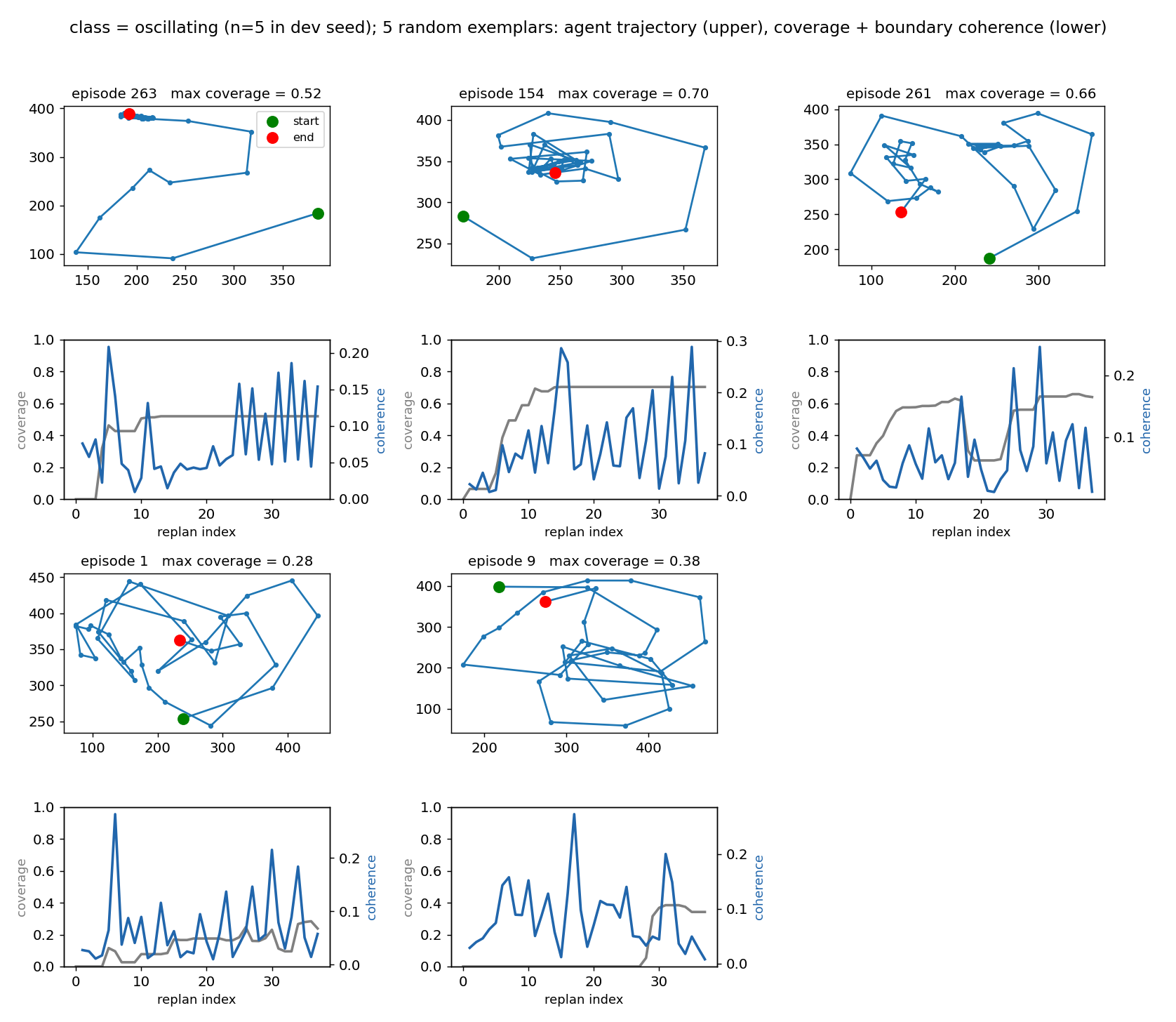}
\caption{Author-inspected \emph{oscillating} exemplars (dev seed; five failures of this
class exist, all shown). Panels as in Fig.~\ref{supp:fig:supp-tax-nearmiss}.}
\label{supp:fig:supp-tax-osc}
\end{figure*}

\begin{figure*}[p]
\centering
\includegraphics[width=\textwidth]{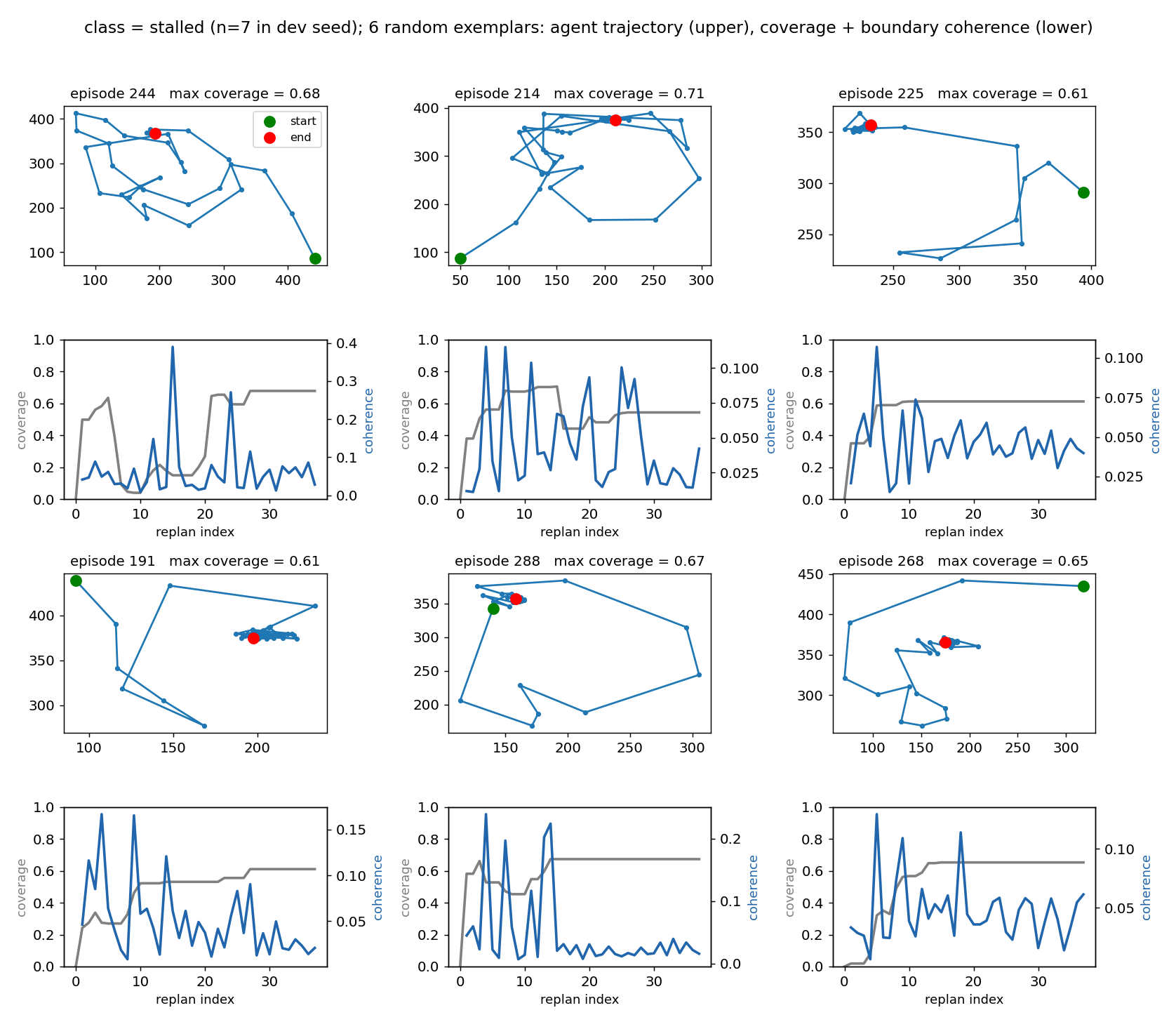}
\caption{Author-inspected \emph{stalled} exemplars (dev seed). Panels as in
Fig.~\ref{supp:fig:supp-tax-nearmiss}.}
\label{supp:fig:supp-tax-stalled}
\end{figure*}

\begin{figure*}[p]
\centering
\includegraphics[width=\textwidth]{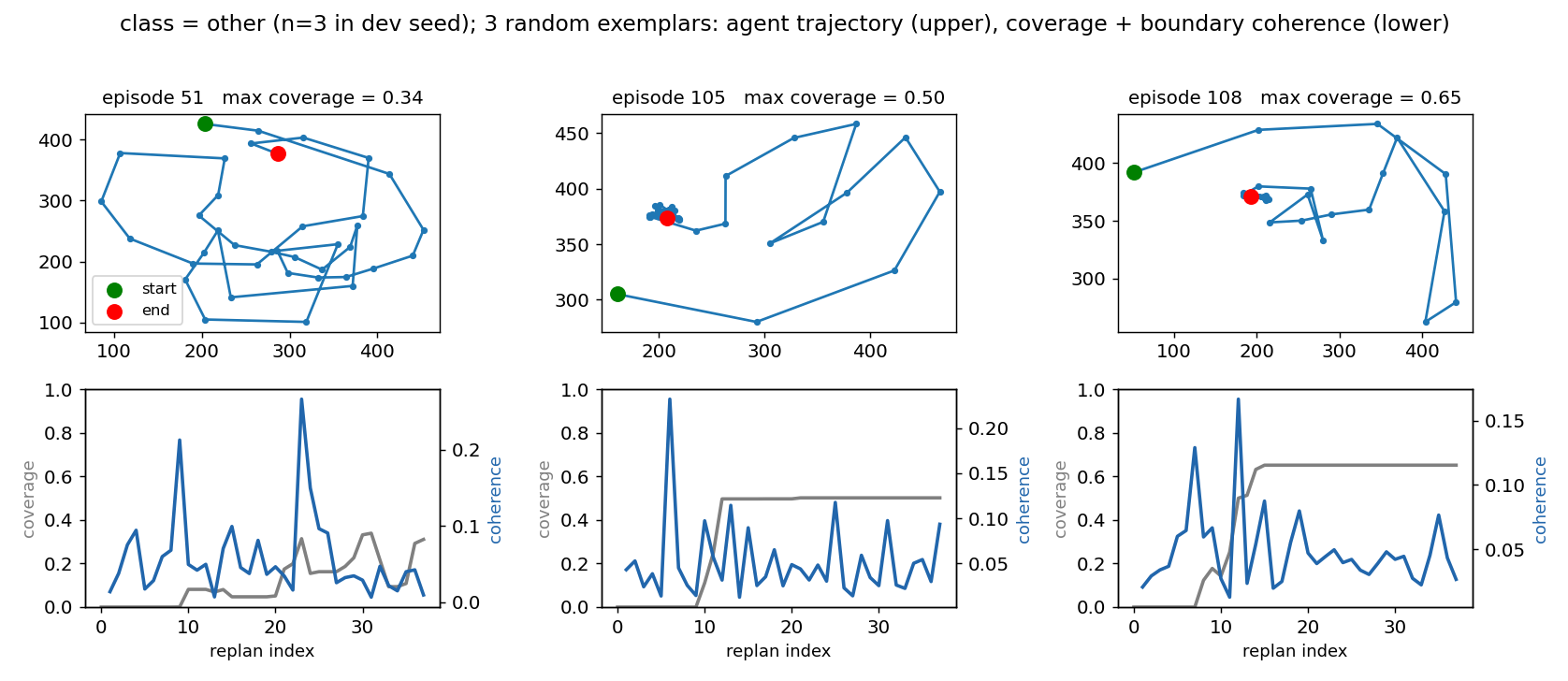}
\caption{Author-inspected ``other'' exemplars (dev seed; all three shown). Two of the
three visually resemble stalls that fell just above the quartile motion cutoff ---
consistent with the heuristics erring by under-assigning named classes into the
catch-all. Panels as in Fig.~\ref{supp:fig:supp-tax-nearmiss}.}
\label{supp:fig:supp-tax-other}
\end{figure*}

Automatic labels (failures only): \emph{near-miss} = max normalized reward (coverage
relative to the 95\% success threshold) $\ge$0.8;
\emph{stalled} = bottom-quartile late motion (sum of $|\Delta|$ agent position over final
8 replans); \emph{oscillating} = top-quartile mean boundary coherence; \emph{other} =
remainder. Quartiles are computed separately per run among failures, not fixed on the
development seed. Table~\ref{supp:tab:supp-taxonomy} gives counts and per-type AUROCs.
Coherence-defined oscillation cannot independently explain coherence detectability;
reweighting is descriptive. Robustness to independent labels was not established.
\paragraph{Author verification.} For each class we sampled up to six episodes (six where
available; the dev seed has only five oscillating and three ``other'' failures) and
inspected agent-trajectory and coverage/coherence plots
(Figs.~\ref{supp:fig:supp-tax-nearmiss}--\ref{supp:fig:supp-tax-other}). Agreement between the heuristic label and the author-assigned label was 17/20
(near-miss 6/6; oscillating 5/5; stalled 6/6; ``other'' 0/3 --- two of the three inspected
``other'' episodes visually resemble stalls that fell just above the quartile motion
cutoff, i.e., the heuristics err by \emph{under}-assigning the named classes into the
catch-all, not by fabricating them). The inspection was neither blinded nor independent ground-truth labeling. The taxonomy
remains descriptive: labels are one-dimensional heuristics with quartile-based boundaries.

\section{Reproducibility: Submitted Package}
\label{supp:sec:repro}
The code/data package supplied with the conference submission contains the full pipeline and the JSON artifacts every table in the
main paper and this supplement derives from. Every table in this supplement is produced
from these artifacts. This public version corrects paper-side reporting and statistical
labels against the archived analyses; the original result files remain unchanged.
Table~\ref{supp:tab:supp-manifest} is the package manifest; the right column gives the single
command that regenerates each artifact.

\paragraph{Environment.} Ubuntu 24.04 (Linux 6.11, glibc 2.39); Python 3.10.20; PyTorch
2.10.0+cu128 (CUDA 12.8, driver 595.45); LeRobot 0.4.4; gym-pusht with pymunk 6.11.1;
robosuite 1.4.1 with mujoco 2.3.7; gymnasium 1.3.0; NumPy 2.2.6; scikit-learn 1.7.2.
Hardware: one NVIDIA H200 NVL (141\,GB); nothing in the pipeline requires more than a
single GPU. \texttt{setup\_env.sh} and \texttt{requirements.freeze.txt} pin the
environment; version-sensitive pins that matter: pymunk 6.11.1 (7.x removes
\texttt{add\_collision\_handler}), mujoco 2.3.7 (3.x breaks robosuite 1.4.1), and
LeRobot 0.4.4 with \texttt{--policy.crop\_shape=[84,84]} passed explicitly (the 0.4.4
default of no random crop is the weak-regime ablation).

\begin{table*}[!htbp]
\centering\small
\begin{tabular}{p{0.30\textwidth}p{0.64\textwidth}}
\toprule
\multicolumn{2}{l}{\emph{In the ZIP} ($<$2\,MB total)} \\
\midrule
\texttt{README.md}, \texttt{setup\_env.sh}, \texttt{requirements.freeze.txt} &
  entry point; environment build (conda + pip pins); per-checkpoint training commands \\
\texttt{guard/} & signal library: collection wrapper, boundary coherence, STAC variants,
  dispersion, OOD, recovery controllers \\
\texttt{envs/} & Push-T and robomimic harnesses (identical rollout interface) \\
\texttt{experiments/} & all collection and analysis scripts, one per artifact below \\
\texttt{results/final/report.json} & per-seed detection, prefix-$W$ sweep, $K$-ablation \\
\texttt{results/final/controls.json} & permutation nulls, survivor decomposition, repair CIs \\
\texttt{results/final/extras.json} & learned probes, time-stratified null, yield sweeps,
  taxonomy \\
\path{results/final/tide_like.json}, generated tables/figures & supplement artifacts \\
\midrule
\multicolumn{2}{l}{\emph{Regenerated by one command each} (sizes preclude ZIP inclusion)} \\
\midrule
checkpoints (41\,GB) & \texttt{lerobot-train} with the exact commands in
  \texttt{README.md}; 0.5--2 GPU-h per policy \\
\texttt{results/logs\_*/rich\_logs.pkl} (217\,MB) & \texttt{python
  experiments/collect\_logs.py --benchmark \{pusht,square\} --ckpt \dots}; per-replan raw
  overlap sample blocks (float16), policy embedding, agent position, reward --- every
  signal in this paper is recomputable offline from these \\
analysis JSONs from logs & \texttt{final\_report.py} $\rightarrow$
  \texttt{permutation\_null.py} $\rightarrow$ \texttt{audit\_extras.py} $\rightarrow$
  \texttt{make\_supplement.py} (this order; each names its output above) \\
\bottomrule
\end{tabular}
\caption{Submitted-package manifest. Reviewers can audit every reported number directly
from the shipped JSONs; full regeneration from scratch (training $\rightarrow$
collection $\rightarrow$ analysis) is a documented four-command chain per run.}
\label{supp:tab:supp-manifest}
\end{table*}

\begin{table*}[!htbp]
\centering\small
\begin{tabular}{p{0.17\textwidth}p{0.22\textwidth}ccccc}
\toprule
run & signal & max-agg [95\% CI] & CUSUM & prefix-$W$8 & excess & $p$ \\
\midrule
Push-T strong (dev) & Boundary coh.\ (min) & 0.668 [0.58,0.75] & 0.910 & 0.590 & +0.016 & 0.36 \\
Push-T strong (dev) & Boundary coh.\ (mean) & 0.674 [0.58,0.76] & 0.920 & --- & --- & --- \\
Push-T strong (dev) & STAC (energy) & 0.689 [0.60,0.77] & 0.918 & 0.614 & +0.042 & 0.14 \\
Push-T strong (dev) & STAC (MMD) & 0.692 [0.61,0.77] & 0.968 & 0.576 & +0.045 & 0.16 \\
Push-T strong (dev) & STAC (Chamfer) & 0.683 [0.60,0.77] & 0.919 & --- & --- & --- \\
Push-T strong (dev) & Dispersion & 0.599 [0.50,0.69] & 0.884 & 0.560 & -0.047 & 0.85 \\
Push-T strong (dev) & Embedding OOD & 0.486 [0.39,0.58] & 0.863 & 0.481 & -0.160 & 1.00 \\
Push-T strong (dev) & TIDE-like (exec.\ inter-chunk) & 0.669 [0.58,0.76] & --- & 0.583 & --- & --- \\
\midrule
Push-T strong (seed A) & Boundary coh.\ (min) & 0.731 [0.65,0.81] & 0.928 & 0.527 & +0.095 & 0.02 \\
Push-T strong (seed A) & Boundary coh.\ (mean) & 0.735 [0.65,0.82] & 0.932 & --- & --- & --- \\
Push-T strong (seed A) & STAC (energy) & 0.720 [0.63,0.80] & 0.925 & 0.513 & +0.080 & 0.03 \\
Push-T strong (seed A) & STAC (MMD) & 0.747 [0.67,0.82] & 0.953 & 0.513 & +0.112 & .004 \\
Push-T strong (seed A) & STAC (Chamfer) & 0.715 [0.63,0.80] & 0.927 & --- & --- & --- \\
Push-T strong (seed A) & Dispersion & 0.575 [0.48,0.67] & 0.874 & 0.397 & -0.064 & 0.93 \\
Push-T strong (seed A) & Embedding OOD & 0.625 [0.54,0.72] & 0.916 & 0.604 & -0.011 & 0.59 \\
Push-T strong (seed A) & TIDE-like (exec.\ inter-chunk) & 0.736 [0.65,0.81] & --- & 0.518 & --- & --- \\
\midrule
Push-T strong (seed B) & Boundary coh.\ (min) & 0.661 [0.57,0.75] & 0.889 & 0.603 & +0.023 & 0.29 \\
Push-T strong (seed B) & Boundary coh.\ (mean) & 0.637 [0.54,0.72] & 0.889 & --- & --- & --- \\
Push-T strong (seed B) & STAC (energy) & 0.624 [0.53,0.71] & 0.882 & 0.596 & -0.013 & 0.61 \\
Push-T strong (seed B) & STAC (MMD) & 0.638 [0.55,0.72] & 0.957 & 0.511 & +0.001 & 0.52 \\
Push-T strong (seed B) & STAC (Chamfer) & 0.627 [0.54,0.72] & 0.890 & --- & --- & --- \\
Push-T strong (seed B) & Dispersion & 0.582 [0.49,0.68] & 0.826 & 0.492 & -0.054 & 0.89 \\
Push-T strong (seed B) & Embedding OOD & 0.591 [0.50,0.68] & 0.838 & 0.574 & -0.046 & 0.84 \\
Push-T strong (seed B) & TIDE-like (exec.\ inter-chunk) & 0.619 [0.52,0.71] & --- & 0.589 & --- & --- \\
\bottomrule
\end{tabular}
\caption{Full per-seed detection results, Push-T strong regime (3 seeds): episode-max AUROC with bootstrap 95\% CIs (2000 resamples, episode level), CUSUM aggregation, leak-free prefix-$W{=}8$, and excess over the length-preserving permutation null (500 shuffles). Splits: episode-level 50/50 calibration/test, calibration success-only. $p$ = one-sided permutation $p$-value of the max-agg AUROC against its length-preserving null (500 shuffles, add-one corrected; minimum attainable $1/501{\approx}0.002$); uncorrected for multiplicity --- the paper's claims rest on within-family replication across seeds, not single cells.}
\label{supp:tab:supp-perseed-strong}
\end{table*}

\begin{table*}[!htbp]
\centering\small
\begin{tabular}{p{0.17\textwidth}p{0.22\textwidth}ccccc}
\toprule
run & signal & max-agg [95\% CI] & CUSUM & prefix-$W$8 & excess & $p$ \\
\midrule
Push-T weak (w1) & Boundary coh.\ (min) & 0.600 [0.48,0.71] & 0.957 & 0.538 & -0.013 & 0.58 \\
Push-T weak (w1) & Boundary coh.\ (mean) & 0.598 [0.48,0.71] & 0.957 & --- & --- & --- \\
Push-T weak (w1) & STAC (energy) & 0.612 [0.49,0.72] & 0.958 & 0.536 & -0.001 & 0.52 \\
Push-T weak (w1) & STAC (MMD) & 0.851 [0.78,0.91] & 0.978 & 0.635 & +0.238 & .002 \\
Push-T weak (w1) & STAC (Chamfer) & 0.608 [0.49,0.72] & 0.958 & --- & --- & --- \\
Push-T weak (w1) & Dispersion & 0.371 [0.27,0.47] & 0.768 & 0.411 & -0.243 & 1.00 \\
Push-T weak (w1) & Embedding OOD & 0.710 [0.62,0.79] & 0.982 & 0.643 & +0.099 & 0.02 \\
Push-T weak (w1) & TIDE-like (exec.\ inter-chunk) & 0.601 [0.48,0.71] & --- & 0.539 & --- & --- \\
\midrule
Push-T weak (w2) & Boundary coh.\ (min) & 0.704 [0.58,0.81] & 0.983 & 0.680 & +0.079 & 0.08 \\
Push-T weak (w2) & Boundary coh.\ (mean) & 0.690 [0.57,0.80] & 0.983 & --- & --- & --- \\
Push-T weak (w2) & STAC (energy) & 0.697 [0.57,0.81] & 0.984 & 0.676 & +0.074 & 0.09 \\
Push-T weak (w2) & STAC (MMD) & 0.802 [0.71,0.88] & 0.989 & 0.680 & +0.176 & .002 \\
Push-T weak (w2) & STAC (Chamfer) & 0.702 [0.58,0.81] & 0.984 & --- & --- & --- \\
Push-T weak (w2) & Dispersion & 0.550 [0.45,0.65] & 0.857 & 0.480 & -0.072 & 0.91 \\
Push-T weak (w2) & Embedding OOD & 0.627 [0.53,0.73] & 0.987 & 0.438 & +0.007 & 0.45 \\
Push-T weak (w2) & TIDE-like (exec.\ inter-chunk) & 0.688 [0.56,0.80] & --- & 0.674 & --- & --- \\
\midrule
Push-T weak (w3) & Boundary coh.\ (min) & 0.584 [0.47,0.69] & 0.949 & 0.574 & -0.035 & 0.74 \\
Push-T weak (w3) & Boundary coh.\ (mean) & 0.583 [0.46,0.69] & 0.948 & --- & --- & --- \\
Push-T weak (w3) & STAC (energy) & 0.584 [0.47,0.69] & 0.947 & 0.575 & -0.035 & 0.74 \\
Push-T weak (w3) & STAC (MMD) & 0.751 [0.65,0.84] & 0.970 & 0.603 & +0.133 & 0.01 \\
Push-T weak (w3) & STAC (Chamfer) & 0.582 [0.46,0.69] & 0.947 & --- & --- & --- \\
Push-T weak (w3) & Dispersion & 0.456 [0.35,0.56] & 0.839 & 0.520 & -0.164 & 1.00 \\
Push-T weak (w3) & Embedding OOD & 0.665 [0.57,0.75] & 0.961 & 0.536 & +0.047 & 0.16 \\
Push-T weak (w3) & TIDE-like (exec.\ inter-chunk) & 0.581 [0.47,0.69] & --- & 0.580 & --- & --- \\
\midrule
Push-T mid (60k) & Boundary coh.\ (min) & 0.706 [0.60,0.80] & 0.963 & 0.615 & +0.078 & 0.07 \\
Push-T mid (60k) & Boundary coh.\ (mean) & 0.686 [0.58,0.79] & 0.963 & --- & --- & --- \\
Push-T mid (60k) & STAC (energy) & 0.689 [0.58,0.80] & 0.961 & 0.605 & +0.063 & 0.14 \\
Push-T mid (60k) & STAC (MMD) & 0.842 [0.76,0.91] & 0.979 & 0.647 & +0.212 & .002 \\
Push-T mid (60k) & STAC (Chamfer) & 0.683 [0.58,0.79] & 0.962 & --- & --- & --- \\
Push-T mid (60k) & Dispersion & 0.460 [0.35,0.57] & 0.906 & 0.526 & -0.166 & 1.00 \\
Push-T mid (60k) & Embedding OOD & 0.768 [0.68,0.85] & 0.982 & 0.631 & +0.139 & .002 \\
Push-T mid (60k) & TIDE-like (exec.\ inter-chunk) & 0.696 [0.59,0.81] & --- & 0.612 & --- & --- \\
\bottomrule
\end{tabular}
\caption{Full per-seed detection results, Push-T degraded regime (3 crop-ablated seeds; 1 undertrained 60k checkpoint): episode-max AUROC with bootstrap 95\% CIs (2000 resamples, episode level), CUSUM aggregation, leak-free prefix-$W{=}8$, and excess over the length-preserving permutation null (500 shuffles). Splits: episode-level 50/50 calibration/test, calibration success-only. $p$ = one-sided permutation $p$-value of the max-agg AUROC against its length-preserving null (500 shuffles, add-one corrected; minimum attainable $1/501{\approx}0.002$); uncorrected for multiplicity --- the paper's claims rest on within-family replication across seeds, not single cells.}
\label{supp:tab:supp-perseed-weak}
\end{table*}

\begin{table*}[!htbp]
\centering\small
\begin{tabular}{p{0.17\textwidth}p{0.22\textwidth}ccccc}
\toprule
run & signal & max-agg [95\% CI] & CUSUM & prefix-$W$8 & excess & $p$ \\
\midrule
Square weak (A) & Boundary coh.\ (min) & 0.534 [0.45,0.62] & 0.856 & 0.584 & -0.148 & 0.99 \\
Square weak (A) & Boundary coh.\ (mean) & 0.506 [0.42,0.60] & 0.823 & --- & --- & --- \\
Square weak (A) & STAC (energy) & 0.493 [0.41,0.59] & 0.814 & 0.539 & -0.188 & 1.00 \\
Square weak (A) & STAC (MMD) & 0.600 [0.50,0.70] & 0.996 & 0.637 & -0.084 & 0.94 \\
Square weak (A) & STAC (Chamfer) & 0.492 [0.40,0.59] & 0.861 & --- & --- & --- \\
Square weak (A) & Dispersion & 0.298 [0.22,0.39] & 0.812 & 0.328 & -0.384 & 1.00 \\
Square weak (A) & Embedding OOD & 0.891 [0.83,0.94] & 0.996 & 0.809 & +0.214 & .002 \\
Square weak (A) & TIDE-like (exec.\ inter-chunk) & 0.495 [0.41,0.59] & --- & 0.505 & --- & --- \\
\midrule
Square weak (B) & Boundary coh.\ (min) & 0.400 [0.28,0.53] & 0.854 & 0.647 & -0.270 & 1.00 \\
Square weak (B) & Boundary coh.\ (mean) & 0.362 [0.25,0.48] & 0.812 & --- & --- & --- \\
Square weak (B) & STAC (energy) & 0.316 [0.21,0.43] & 0.810 & 0.708 & -0.352 & 1.00 \\
Square weak (B) & STAC (MMD) & 0.666 [0.53,0.80] & 0.989 & 0.843 & +0.002 & 0.49 \\
Square weak (B) & STAC (Chamfer) & 0.336 [0.22,0.46] & 0.867 & --- & --- & --- \\
Square weak (B) & Dispersion & 0.192 [0.12,0.27] & 0.785 & 0.591 & -0.475 & 1.00 \\
Square weak (B) & Embedding OOD & 0.929 [0.88,0.97] & 0.998 & 0.913 & +0.259 & .002 \\
Square weak (B) & TIDE-like (exec.\ inter-chunk) & 0.361 [0.25,0.48] & --- & 0.655 & --- & --- \\
\midrule
Can strong & Boundary coh.\ (min) & 0.866 [0.80,0.92] & 0.962 & 0.578 & +0.124 & .002 \\
Can strong & Boundary coh.\ (mean) & 0.858 [0.79,0.92] & 0.961 & --- & --- & --- \\
Can strong & STAC (energy) & 0.810 [0.73,0.88] & 0.960 & 0.562 & +0.070 & 0.06 \\
Can strong & STAC (MMD) & 0.650 [0.55,0.74] & 0.990 & 0.521 & -0.092 & 0.98 \\
Can strong & STAC (Chamfer) & 0.801 [0.73,0.87] & 0.960 & --- & --- & --- \\
Can strong & Dispersion & 0.456 [0.32,0.57] & 0.950 & 0.337 & -0.285 & 1.00 \\
Can strong & Embedding OOD & 0.684 [0.55,0.81] & 0.990 & 0.617 & -0.058 & 0.91 \\
Can strong & TIDE-like (exec.\ inter-chunk) & 0.854 [0.79,0.91] & --- & 0.563 & --- & --- \\
\bottomrule
\end{tabular}
\caption{Full per-seed detection results, robomimic Square weak regime (2 seeds) and Can strong regime (1 seed): episode-max AUROC with bootstrap 95\% CIs (2000 resamples, episode level), CUSUM aggregation, leak-free prefix-$W{=}8$, and excess over the length-preserving permutation null (500 shuffles). Splits: episode-level 50/50 calibration/test, calibration success-only. $p$ = one-sided permutation $p$-value of the max-agg AUROC against its length-preserving null (500 shuffles, add-one corrected; minimum attainable $1/501{\approx}0.002$); uncorrected for multiplicity --- the paper's claims rest on within-family replication across seeds, not single cells.}
\label{supp:tab:supp-perseed-square}
\end{table*}

\begin{table*}[!htbp]
\centering\small
\begin{tabular}{p{0.12\textwidth}p{0.14\textwidth}ccccc}
\toprule
run & signal & $W$4 & $W$6 & $W$8 & $W$10 & $W$12 \\
\midrule
Push-T strong (dev) & Boundary coh.\ (min) & 0.57 [0.48,0.66] & 0.61 [0.51,0.69] & 0.59 [0.50,0.68] & 0.56 [0.46,0.65] & 0.57 [0.48,0.67] \\
Push-T strong (dev) & STAC (energy) & 0.59 [0.50,0.69] & 0.64 [0.54,0.73] & 0.61 [0.52,0.71] & 0.58 [0.49,0.67] & 0.58 [0.48,0.67] \\
Push-T strong (dev) & STAC (MMD) & 0.49 [0.39,0.58] & 0.53 [0.43,0.63] & 0.58 [0.48,0.67] & 0.57 [0.47,0.67] & 0.60 [0.50,0.70] \\
Push-T strong (dev) & Dispersion & 0.62 [0.53,0.72] & 0.64 [0.55,0.73] & 0.56 [0.47,0.66] & 0.48 [0.39,0.58] & 0.43 [0.34,0.53] \\
Push-T strong (dev) & Embedding OOD & 0.50 [0.41,0.60] & 0.49 [0.40,0.59] & 0.48 [0.38,0.58] & 0.47 [0.37,0.56] & 0.46 [0.36,0.55] \\
\midrule
Push-T strong (seed A) & Boundary coh.\ (min) & 0.53 [0.44,0.63] & 0.56 [0.46,0.65] & 0.53 [0.43,0.62] & 0.55 [0.46,0.64] & 0.55 [0.45,0.65] \\
Push-T strong (seed A) & STAC (energy) & 0.55 [0.45,0.65] & 0.55 [0.46,0.64] & 0.51 [0.42,0.61] & 0.52 [0.43,0.61] & 0.51 [0.41,0.60] \\
Push-T strong (seed A) & STAC (MMD) & 0.57 [0.48,0.67] & 0.54 [0.45,0.64] & 0.51 [0.42,0.61] & 0.56 [0.47,0.66] & 0.59 [0.49,0.68] \\
Push-T strong (seed A) & Dispersion & 0.49 [0.39,0.58] & 0.43 [0.33,0.52] & 0.40 [0.31,0.49] & 0.40 [0.31,0.49] & 0.39 [0.30,0.48] \\
Push-T strong (seed A) & Embedding OOD & 0.61 [0.52,0.70] & 0.62 [0.52,0.71] & 0.60 [0.51,0.70] & 0.60 [0.50,0.69] & 0.61 [0.51,0.70] \\
\midrule
Push-T strong (seed B) & Boundary coh.\ (min) & 0.51 [0.42,0.60] & 0.54 [0.45,0.64] & 0.60 [0.51,0.69] & 0.60 [0.51,0.70] & 0.57 [0.48,0.66] \\
Push-T strong (seed B) & STAC (energy) & 0.53 [0.43,0.62] & 0.57 [0.48,0.67] & 0.60 [0.50,0.69] & 0.59 [0.50,0.69] & 0.55 [0.46,0.65] \\
Push-T strong (seed B) & STAC (MMD) & 0.50 [0.41,0.60] & 0.51 [0.42,0.61] & 0.51 [0.42,0.61] & 0.52 [0.42,0.61] & 0.53 [0.43,0.62] \\
Push-T strong (seed B) & Dispersion & 0.44 [0.34,0.53] & 0.51 [0.41,0.60] & 0.49 [0.40,0.57] & 0.48 [0.39,0.58] & 0.46 [0.37,0.55] \\
Push-T strong (seed B) & Embedding OOD & 0.57 [0.48,0.66] & 0.56 [0.47,0.65] & 0.57 [0.49,0.67] & 0.58 [0.48,0.67] & 0.57 [0.48,0.67] \\
\bottomrule
\end{tabular}
\caption{Full prefix-conditional sweep, Push-T strong regime (3 seeds): AUROC at decision replan $W\in\{4,\dots,12\}$ (among episodes still running at $W$, predict the eventual outcome from $\max_{t\le W}s_t$), with episode-level bootstrap 95\% CIs. Eligible populations per $W$ in Table~\ref{supp:tab:supp-prefixw-meta}. The main paper reports $W{=}8$ alongside this full task- and horizon-dependent sweep.}
\label{supp:tab:supp-prefixw-strong}
\end{table*}

\begin{table*}[!htbp]
\centering\small
\begin{tabular}{p{0.12\textwidth}p{0.14\textwidth}ccccc}
\toprule
run & signal & $W$4 & $W$6 & $W$8 & $W$10 & $W$12 \\
\midrule
Push-T weak (w1) & Boundary coh.\ (min) & 0.59 [0.47,0.69] & 0.55 [0.44,0.66] & 0.54 [0.43,0.64] & 0.60 [0.49,0.70] & 0.62 [0.52,0.73] \\
Push-T weak (w1) & STAC (energy) & 0.59 [0.48,0.70] & 0.56 [0.45,0.67] & 0.54 [0.43,0.64] & 0.60 [0.49,0.70] & 0.62 [0.51,0.73] \\
Push-T weak (w1) & STAC (MMD) & 0.61 [0.51,0.71] & 0.63 [0.53,0.72] & 0.63 [0.54,0.73] & 0.72 [0.63,0.81] & 0.75 [0.66,0.83] \\
Push-T weak (w1) & Dispersion & 0.58 [0.48,0.69] & 0.46 [0.35,0.58] & 0.41 [0.31,0.52] & 0.36 [0.26,0.47] & 0.35 [0.25,0.45] \\
Push-T weak (w1) & Embedding OOD & 0.66 [0.55,0.76] & 0.62 [0.52,0.72] & 0.64 [0.54,0.74] & 0.64 [0.54,0.74] & 0.65 [0.54,0.74] \\
\midrule
Push-T weak (w2) & Boundary coh.\ (min) & 0.64 [0.54,0.74] & 0.69 [0.60,0.79] & 0.68 [0.58,0.77] & 0.69 [0.60,0.78] & 0.68 [0.57,0.78] \\
Push-T weak (w2) & STAC (energy) & 0.65 [0.55,0.74] & 0.70 [0.60,0.79] & 0.68 [0.57,0.77] & 0.69 [0.59,0.78] & 0.68 [0.57,0.78] \\
Push-T weak (w2) & STAC (MMD) & 0.60 [0.49,0.71] & 0.66 [0.56,0.76] & 0.68 [0.57,0.78] & 0.66 [0.55,0.76] & 0.65 [0.54,0.75] \\
Push-T weak (w2) & Dispersion & 0.50 [0.40,0.62] & 0.51 [0.40,0.61] & 0.48 [0.38,0.58] & 0.46 [0.37,0.56] & 0.44 [0.34,0.54] \\
Push-T weak (w2) & Embedding OOD & 0.43 [0.34,0.53] & 0.44 [0.35,0.54] & 0.44 [0.34,0.54] & 0.47 [0.37,0.57] & 0.47 [0.37,0.56] \\
\midrule
Push-T weak (w3) & Boundary coh.\ (min) & 0.59 [0.49,0.69] & 0.58 [0.48,0.70] & 0.57 [0.46,0.68] & 0.60 [0.49,0.71] & 0.60 [0.49,0.71] \\
Push-T weak (w3) & STAC (energy) & 0.59 [0.49,0.69] & 0.59 [0.48,0.70] & 0.58 [0.47,0.69] & 0.60 [0.49,0.71] & 0.61 [0.49,0.71] \\
Push-T weak (w3) & STAC (MMD) & 0.52 [0.42,0.63] & 0.54 [0.43,0.64] & 0.60 [0.50,0.69] & 0.66 [0.56,0.75] & 0.69 [0.59,0.77] \\
Push-T weak (w3) & Dispersion & 0.63 [0.54,0.72] & 0.59 [0.49,0.69] & 0.52 [0.42,0.62] & 0.50 [0.40,0.61] & 0.38 [0.29,0.48] \\
Push-T weak (w3) & Embedding OOD & 0.55 [0.45,0.65] & 0.54 [0.44,0.64] & 0.54 [0.44,0.64] & 0.55 [0.45,0.65] & 0.57 [0.47,0.66] \\
\midrule
Push-T mid (60k) & Boundary coh.\ (min) & 0.62 [0.51,0.73] & 0.63 [0.51,0.74] & 0.62 [0.50,0.72] & 0.60 [0.48,0.71] & 0.62 [0.50,0.72] \\
Push-T mid (60k) & STAC (energy) & 0.62 [0.51,0.73] & 0.61 [0.50,0.73] & 0.60 [0.48,0.72] & 0.59 [0.47,0.70] & 0.60 [0.49,0.71] \\
Push-T mid (60k) & STAC (MMD) & 0.60 [0.49,0.71] & 0.62 [0.52,0.73] & 0.65 [0.54,0.74] & 0.69 [0.59,0.78] & 0.70 [0.60,0.80] \\
Push-T mid (60k) & Dispersion & 0.59 [0.47,0.71] & 0.54 [0.43,0.66] & 0.53 [0.41,0.63] & 0.49 [0.38,0.59] & 0.47 [0.37,0.58] \\
Push-T mid (60k) & Embedding OOD & 0.60 [0.50,0.70] & 0.62 [0.52,0.72] & 0.63 [0.53,0.73] & 0.63 [0.53,0.72] & 0.64 [0.54,0.74] \\
\bottomrule
\end{tabular}
\caption{Full prefix-conditional sweep, Push-T degraded regime (3 crop-ablated seeds; 1 undertrained 60k checkpoint): AUROC at decision replan $W\in\{4,\dots,12\}$ (among episodes still running at $W$, predict the eventual outcome from $\max_{t\le W}s_t$), with episode-level bootstrap 95\% CIs. Eligible populations per $W$ in Table~\ref{supp:tab:supp-prefixw-meta}. The main paper reports $W{=}8$ alongside this full task- and horizon-dependent sweep.}
\label{supp:tab:supp-prefixw-weak}
\end{table*}

\begin{table*}[!htbp]
\centering\small
\begin{tabular}{p{0.12\textwidth}p{0.14\textwidth}ccccc}
\toprule
run & signal & $W$4 & $W$6 & $W$8 & $W$10 & $W$12 \\
\midrule
Square weak (A) & Boundary coh.\ (min) & 0.58 [0.48,0.68] & 0.60 [0.50,0.70] & 0.58 [0.49,0.68] & 0.50 [0.41,0.59] & 0.49 [0.39,0.59] \\
Square weak (A) & STAC (energy) & 0.61 [0.51,0.71] & 0.62 [0.52,0.72] & 0.54 [0.44,0.64] & 0.45 [0.36,0.55] & 0.44 [0.35,0.53] \\
Square weak (A) & STAC (MMD) & 0.66 [0.57,0.75] & 0.67 [0.58,0.76] & 0.64 [0.54,0.73] & 0.62 [0.52,0.71] & 0.59 [0.49,0.68] \\
Square weak (A) & Dispersion & 0.30 [0.22,0.40] & 0.41 [0.32,0.51] & 0.33 [0.24,0.42] & 0.27 [0.19,0.35] & 0.28 [0.20,0.36] \\
Square weak (A) & Embedding OOD & 0.81 [0.73,0.88] & 0.82 [0.74,0.89] & 0.81 [0.73,0.88] & 0.79 [0.70,0.86] & 0.79 [0.70,0.86] \\
\midrule
Square weak (B) & Boundary coh.\ (min) & 0.64 [0.51,0.77] & 0.66 [0.53,0.79] & 0.65 [0.51,0.78] & 0.59 [0.45,0.72] & 0.58 [0.45,0.71] \\
Square weak (B) & STAC (energy) & 0.71 [0.58,0.84] & 0.73 [0.59,0.85] & 0.71 [0.56,0.85] & 0.56 [0.42,0.69] & 0.53 [0.40,0.67] \\
Square weak (B) & STAC (MMD) & 0.84 [0.76,0.90] & 0.85 [0.79,0.91] & 0.84 [0.75,0.92] & 0.84 [0.74,0.92] & 0.84 [0.73,0.92] \\
Square weak (B) & Dispersion & 0.47 [0.36,0.58] & 0.51 [0.39,0.62] & 0.59 [0.47,0.70] & 0.38 [0.23,0.53] & 0.27 [0.15,0.40] \\
Square weak (B) & Embedding OOD & 0.89 [0.83,0.95] & 0.92 [0.86,0.96] & 0.91 [0.85,0.96] & 0.91 [0.86,0.96] & 0.90 [0.84,0.95] \\
\midrule
Can strong & Boundary coh.\ (min) & 0.57 [0.46,0.68] & 0.51 [0.40,0.62] & 0.58 [0.45,0.71] & 0.69 [0.58,0.79] & 0.74 [0.64,0.82] \\
Can strong & STAC (energy) & 0.59 [0.48,0.70] & 0.52 [0.42,0.63] & 0.56 [0.43,0.69] & 0.63 [0.52,0.75] & 0.70 [0.59,0.79] \\
Can strong & STAC (MMD) & 0.61 [0.49,0.71] & 0.53 [0.44,0.63] & 0.52 [0.41,0.63] & 0.55 [0.44,0.66] & 0.58 [0.47,0.69] \\
Can strong & Dispersion & 0.54 [0.42,0.66] & 0.47 [0.36,0.59] & 0.34 [0.24,0.45] & 0.24 [0.15,0.33] & 0.25 [0.16,0.35] \\
Can strong & Embedding OOD & 0.55 [0.44,0.66] & 0.63 [0.51,0.74] & 0.62 [0.50,0.74] & 0.61 [0.49,0.73] & 0.61 [0.48,0.74] \\
\bottomrule
\end{tabular}
\caption{Full prefix-conditional sweep, robomimic Square weak regime (2 seeds) and Can strong regime (1 seed): AUROC at decision replan $W\in\{4,\dots,12\}$ (among episodes still running at $W$, predict the eventual outcome from $\max_{t\le W}s_t$), with episode-level bootstrap 95\% CIs. Eligible populations per $W$ in Table~\ref{supp:tab:supp-prefixw-meta}. The main paper reports $W{=}8$ alongside this full task- and horizon-dependent sweep.}
\label{supp:tab:supp-prefixw-square}
\end{table*}

\begin{table*}[!htbp]
\centering\small
\begin{tabular}{lccccc}
\toprule
run & $W$4 & $W$6 & $W$8 & $W$10 & $W$12 \\
\midrule
Push-T strong (dev) & 150 (54) & 150 (54) & 148 (54) & 147 (54) & 142 (54) \\
Push-T strong (seed A) & 150 (66) & 150 (66) & 148 (66) & 145 (66) & 144 (66) \\
Push-T strong (seed B) & 150 (63) & 150 (63) & 149 (63) & 148 (63) & 146 (63) \\
Push-T weak (w1) & 150 (112) & 150 (112) & 150 (112) & 150 (112) & 149 (112) \\
Push-T weak (w2) & 150 (112) & 150 (112) & 150 (112) & 149 (112) & 148 (112) \\
Push-T weak (w3) & 150 (109) & 150 (109) & 150 (109) & 149 (109) & 148 (109) \\
Square weak (A) & 150 (111) & 150 (111) & 150 (111) & 150 (111) & 150 (111) \\
Square weak (B) & 150 (128) & 150 (128) & 150 (128) & 150 (128) & 150 (128) \\
Can strong & 150 (32) & 150 (32) & 150 (32) & 150 (32) & 149 (32) \\
Push-T mid (60k) & 150 (115) & 150 (115) & 149 (115) & 149 (115) & 148 (115) \\
\bottomrule
\end{tabular}
\caption{Eligible populations for the prefix-conditional protocol: test episodes with $\ge W$ replans (eventual failures in parentheses). The population shrinks only mildly with $W$ because failures run to the horizon.}
\label{supp:tab:supp-prefixw-meta}
\end{table*}

\begin{table*}[!htbp]
\centering\small
\begin{tabular}{lcccc}
\toprule
run & $K{=}2$ & $K{=}4$ & $K{=}8$ & $K{=}16$ \\
\midrule
Push-T strong (dev) & 0.672 [0.58,0.76] & 0.677 [0.58,0.76] & 0.670 [0.58,0.75] & 0.668 [0.58,0.75] \\
Push-T strong (seed A) & 0.729 [0.65,0.81] & 0.730 [0.65,0.81] & 0.732 [0.65,0.81] & 0.731 [0.65,0.81] \\
Push-T strong (seed B) & 0.650 [0.56,0.74] & 0.660 [0.57,0.75] & 0.660 [0.57,0.75] & 0.661 [0.57,0.75] \\
Push-T weak (w1) & 0.597 [0.48,0.71] & 0.599 [0.48,0.71] & 0.598 [0.48,0.71] & 0.600 [0.48,0.71] \\
Push-T weak (w2) & 0.689 [0.57,0.80] & 0.699 [0.58,0.81] & 0.703 [0.58,0.81] & 0.704 [0.58,0.81] \\
Push-T weak (w3) & 0.584 [0.46,0.69] & 0.584 [0.46,0.69] & 0.584 [0.47,0.69] & 0.584 [0.47,0.69] \\
Square weak (A) & 0.520 [0.44,0.61] & 0.530 [0.45,0.62] & 0.537 [0.45,0.63] & 0.534 [0.45,0.62] \\
Square weak (B) & 0.378 [0.27,0.50] & 0.386 [0.27,0.51] & 0.394 [0.27,0.52] & 0.400 [0.28,0.53] \\
Can strong & 0.861 [0.79,0.92] & 0.864 [0.80,0.92] & 0.863 [0.80,0.92] & 0.866 [0.80,0.92] \\
Push-T mid (60k) & 0.690 [0.59,0.80] & 0.692 [0.59,0.80] & 0.699 [0.60,0.80] & 0.706 [0.60,0.80] \\
\bottomrule
\end{tabular}
\caption{Sample-budget ablation: boundary-coherence episode-max AUROC (bootstrap 95\% CIs) recomputed with $K\in\{2,4,8,16\}$ fresh chunks per replan ($K{<}16$ averages 10 random subsets of the logged $K{=}16$ samples). Values differ from $K{=}16$ by at most 0.022 across all runs and budgets (median 0.01) --- detection quality is not limited by the sampling budget.}
\label{supp:tab:supp-kablation}
\end{table*}

\begin{table*}[!htbp]
\centering\small
\begin{tabular}{lcccc}
\toprule
run & $n{=}10$ & $n{=}20$ & $n{=}40$ & full \\
\midrule
Push-T strong (dev) & 0.19$\pm$0.10 & 0.20$\pm$0.06 & 0.21$\pm$0.05 & 0.21 ($n{=}97$) \\
Push-T strong (seed A) & 0.20$\pm$0.12 & 0.24$\pm$0.09 & 0.28$\pm$0.04 & 0.30 ($n{=}73$) \\
Push-T strong (seed B) & 0.23$\pm$0.09 & 0.26$\pm$0.07 & 0.28$\pm$0.05 & 0.29 ($n{=}87$) \\
Push-T weak (w1) & 0.19$\pm$0.11 & 0.24$\pm$0.00 & 0.24$\pm$0.00 & 0.24 ($n{=}19$) \\
Push-T weak (w2) & 0.15$\pm$0.07 & 0.16$\pm$0.00 & 0.16$\pm$0.00 & 0.16 ($n{=}19$) \\
Push-T weak (w3) & 0.27$\pm$0.07 & 0.29$\pm$0.01 & 0.29$\pm$0.00 & 0.29 ($n{=}23$) \\
Square weak (A) & 0.21$\pm$0.06 & 0.18$\pm$0.00 & 0.18$\pm$0.00 & 0.18 ($n{=}18$) \\
Square weak (B) & 0.24$\pm$0.02 & 0.23$\pm$0.00 & 0.23$\pm$0.00 & 0.23 ($n{=}12$) \\
Can strong & 0.23$\pm$0.13 & 0.24$\pm$0.07 & 0.23$\pm$0.05 & 0.24 ($n{=}123$) \\
Push-T mid (60k) & 0.05$\pm$0.05 & 0.03$\pm$0.00 & 0.03$\pm$0.00 & 0.03 ($n{=}18$) \\
\bottomrule
\end{tabular}
\caption{Deferral-threshold robustness to calibration-set size: realized false-deferral at $\alpha{=}0.3$ (signal: coherence on strong runs, embedding-OOD on weak runs) when the success-only calibration set is subsampled to $n$ episodes (50 draws, mean$\pm$sd; last column = the full set). Weak runs have only 12--23 calibration successes, so subsamples at $n{\ge}20$ coincide with the full set (sd 0). The reported mean false-deferral rates are at or below the nominal target across the shown sizes. This is an empirical observation, not a universal finite-sample guarantee.}
\label{supp:tab:supp-calrobust}
\end{table*}

\begin{table*}[!htbp]
\centering\small
\begin{tabular}{llccccccc}
\toprule
run & sig & SR & cov & timeout ret & timeout handoff & comb.\ ret & comb.\ handoff & handoff earlier \\
\midrule
Push-T strong (dev) & coh & 0.64 & 0.50 & 1.00 & 0.67 & 1.00 & 0.64 & $-$0.03 \\
Push-T strong (A) & coh & 0.52 & 0.41 & 1.00 & 0.72 & 1.00 & 0.58 & $-$0.14 \\
Push-T strong (B) & coh & 0.58 & 0.43 & 1.00 & 0.69 & 1.00 & 0.64 & $-$0.05 \\
Can strong & coh & 0.80 & 0.57 & 1.00 & 0.33 & 1.00 & 0.19 & $-$0.15 \\
Push-T weak (w1) & OOD & 0.25 & 0.19 & 1.00 & 0.86 & 1.00 & 0.25 & $-$0.61 \\
Square weak (A) & OOD & 0.25 & 0.20 & 1.00 & 0.52 & 1.00 & 0.21 & $-$0.31 \\
Square weak (B) & OOD & 0.16 & 0.11 & 1.00 & 0.48 & 1.00 & 0.00 & $-$0.48 \\
pusht-mid:60k & OOD & 0.24 & 0.17 & 1.00 & 0.69 & 1.00 & 0.56 & $-$0.14 \\
\bottomrule
\end{tabular}
\caption{Online detectors combining elapsed time and alarm history (retrospective comparison). At a per-run coverage anchor inside timeout's usable range (0.75 of its maximum non-degenerate coverage), we compare the pure \emph{timeout} rule (defer if still running at $T_0$) with a training-free \emph{combined} rule (defer at the first replan where the running-max alarm crosses a conformal threshold \emph{or} $T_0$ is reached). The comparison allows coverage differences up to 8pp and combined-rule retained success no more than 3pp below timeout; it does not fix coverage exactly. Handoff = median fraction of the episode at first deferral (deferred failures). The combined detector is never later and hands off earlier by an amount that grows with the alarm's discriminability: small on strong Push-T (coherence near its null), largest on the OOD-monitorable weak regimes where the timeout alone is nearly useless (its coverage ceiling $\approx$ the success rate).}
\label{supp:tab:supp-timeaware}
\end{table*}

\begin{table*}[!t]
\centering\small
\begin{tabular}{lccccc}
\toprule
run & raw max & perm.\ null & time-strat.\ null & full-max$|$surv & prefix$|$surv \\
\midrule
Push-T strong (dev) & 0.668 & 0.652 [0.56,0.74] & 0.687 & 0.670 & 0.590 \\
Push-T strong (seed A) & 0.731 & 0.636 [0.54,0.72] & 0.686 & 0.725 & 0.527 \\
Push-T strong (seed B) & 0.661 & 0.638 [0.55,0.72] & 0.693 & 0.657 & 0.603 \\
Push-T weak (w1) & 0.600 & 0.613 [0.50,0.71] & 0.657 & 0.600 & 0.538 \\
Push-T weak (w2) & 0.704 & 0.624 [0.51,0.73] & 0.602 & 0.704 & 0.680 \\
Push-T weak (w3) & 0.584 & 0.619 [0.52,0.71] & 0.634 & 0.584 & 0.574 \\
Square weak (A) & 0.534 & 0.682 [0.58,0.79] & 0.64 & 0.534 & 0.584 \\
Square weak (B) & 0.400 & 0.670 [0.54,0.80] & 0.613 & 0.400 & 0.647 \\
Can strong & 0.866 & 0.741 [0.65,0.83] & 0.822 & 0.866 & 0.578 \\
Push-T mid (60k) & 0.706 & 0.629 [0.52,0.72] & 0.665 & 0.707 & 0.615 \\
\bottomrule
\end{tabular}
\caption{Duration-confounding controls for boundary coherence (per run): raw max-agg AUROC; length-preserving permutation null (mean [2.5\%,97.5\%]); time-stratified permutation null; survivor decomposition at $W{=}8$ (full-episode max on survivors vs.\ prefix on survivors).}
\label{supp:tab:supp-leakage}
\end{table*}

\begin{table*}[!htbp]
\centering\small
\begin{tabular}{lcccccccc}
\toprule
run & $\alpha$ & cov. & retained & false-defer & fail-recall & handoff & saved & EU (.3/.6/.9) \\
\midrule
Push-T strong (dev) & 0.1 & 0.89 & 0.664 & 0.073 & 0.167 & 0.75 & 12.8 & 0.62/0.66/0.69 \\
Push-T strong (dev) & 0.2 & 0.83 & 0.672 & 0.125 & 0.241 & 0.53 & 16.4 & 0.61/0.66/0.71 \\
Push-T strong (dev) & 0.3 & 0.70 & 0.724 & 0.208 & 0.463 & 0.53 & 17.0 & 0.60/0.69/0.78 \\
Push-T strong (dev) & 0.4 & 0.59 & 0.784 & 0.281 & 0.648 & 0.56 & 18.0 & 0.59/0.71/0.83 \\
Push-T strong (dev) & 0.5 & 0.51 & 0.763 & 0.396 & 0.667 & 0.44 & 20.3 & 0.54/0.68/0.83 \\
\midrule
Push-T strong (seed A) & 0.1 & 0.95 & 0.566 & 0.036 & 0.061 & 0.79 & 8.2 & 0.55/0.57/0.58 \\
Push-T strong (seed A) & 0.2 & 0.67 & 0.690 & 0.179 & 0.530 & 0.56 & 16.6 & 0.56/0.66/0.76 \\
Push-T strong (seed A) & 0.3 & 0.58 & 0.678 & 0.298 & 0.576 & 0.43 & 18.2 & 0.52/0.65/0.77 \\
Push-T strong (seed A) & 0.4 & 0.49 & 0.743 & 0.345 & 0.712 & 0.42 & 19.4 & 0.52/0.67/0.82 \\
Push-T strong (seed A) & 0.5 & 0.37 & 0.750 & 0.500 & 0.788 & 0.35 & 22.6 & 0.47/0.66/0.84 \\
\midrule
Push-T strong (seed B) & 0.1 & 0.83 & 0.624 & 0.103 & 0.254 & 0.56 & 14.7 & 0.57/0.62/0.67 \\
Push-T strong (seed B) & 0.2 & 0.74 & 0.613 & 0.218 & 0.317 & 0.53 & 17.6 & 0.53/0.61/0.69 \\
Push-T strong (seed B) & 0.3 & 0.63 & 0.653 & 0.287 & 0.476 & 0.47 & 19.3 & 0.52/0.63/0.74 \\
Push-T strong (seed B) & 0.4 & 0.53 & 0.700 & 0.356 & 0.619 & 0.44 & 19.5 & 0.51/0.65/0.79 \\
Push-T strong (seed B) & 0.5 & 0.41 & 0.721 & 0.494 & 0.730 & 0.33 & 22.5 & 0.47/0.65/0.83 \\
\midrule
Push-T weak (w1) & 0.1 & 0.67 & 0.356 & 0.053 & 0.420 & 0.33 & 24.2 & 0.34/0.44/0.54 \\
Push-T weak (w1) & 0.2 & 0.60 & 0.378 & 0.105 & 0.500 & 0.29 & 24.4 & 0.35/0.47/0.59 \\
Push-T weak (w1) & 0.3 & 0.49 & 0.397 & 0.237 & 0.607 & 0.14 & 26.7 & 0.35/0.50/0.65 \\
Push-T weak (w1) & 0.4 & 0.43 & 0.359 & 0.395 & 0.634 & 0.08 & 28.9 & 0.33/0.50/0.67 \\
Push-T weak (w1) & 0.5 & 0.31 & 0.326 & 0.605 & 0.723 & 0.06 & 30.0 & 0.31/0.52/0.72 \\
\midrule
Push-T weak (w2) & 0.1 & 0.99 & 0.255 & 0.000 & 0.009 & 0.06 & 34.0 & 0.26/0.26/0.26 \\
Push-T weak (w2) & 0.2 & 0.75 & 0.286 & 0.158 & 0.286 & 0.06 & 27.4 & 0.29/0.36/0.44 \\
Push-T weak (w2) & 0.3 & 0.73 & 0.294 & 0.158 & 0.312 & 0.03 & 27.6 & 0.30/0.38/0.46 \\
Push-T weak (w2) & 0.4 & 0.63 & 0.309 & 0.237 & 0.420 & 0.06 & 26.9 & 0.31/0.42/0.53 \\
Push-T weak (w2) & 0.5 & 0.57 & 0.326 & 0.263 & 0.482 & 0.1 & 26.7 & 0.32/0.44/0.57 \\
\midrule
Push-T weak (w3) & 0.1 & 0.68 & 0.363 & 0.098 & 0.404 & 0.24 & 26.7 & 0.34/0.44/0.54 \\
Push-T weak (w3) & 0.2 & 0.62 & 0.366 & 0.171 & 0.459 & 0.22 & 26.9 & 0.34/0.46/0.57 \\
Push-T weak (w3) & 0.3 & 0.55 & 0.354 & 0.293 & 0.514 & 0.18 & 28.1 & 0.33/0.47/0.60 \\
Push-T weak (w3) & 0.4 & 0.49 & 0.365 & 0.341 & 0.569 & 0.11 & 29.0 & 0.33/0.48/0.64 \\
Push-T weak (w3) & 0.5 & 0.42 & 0.381 & 0.415 & 0.642 & 0.11 & 28.8 & 0.33/0.51/0.68 \\
\midrule
Square weak (A) & 0.1 & 0.53 & 0.456 & 0.077 & 0.613 & 0.39 & 28.6 & 0.38/0.52/0.67 \\
Square weak (A) & 0.2 & 0.49 & 0.452 & 0.154 & 0.640 & 0.38 & 29.4 & 0.37/0.53/0.68 \\
Square weak (A) & 0.3 & 0.31 & 0.681 & 0.179 & 0.865 & 0.3 & 31.7 & 0.42/0.62/0.83 \\
Square weak (A) & 0.4 & 0.27 & 0.725 & 0.256 & 0.901 & 0.23 & 35.8 & 0.41/0.63/0.85 \\
Square weak (A) & 0.5 & 0.23 & 0.743 & 0.333 & 0.919 & 0.21 & 37.0 & 0.40/0.63/0.86 \\
\midrule
Square weak (B) & 0.1 & 0.38 & 0.386 & 0.000 & 0.727 & 0.04 & 39.6 & 0.33/0.52/0.70 \\
Square weak (B) & 0.2 & 0.32 & 0.438 & 0.045 & 0.789 & 0.02 & 39.3 & 0.34/0.55/0.75 \\
Square weak (B) & 0.3 & 0.23 & 0.500 & 0.227 & 0.867 & 0.0 & 42.4 & 0.35/0.58/0.81 \\
Square weak (B) & 0.4 & 0.19 & 0.552 & 0.273 & 0.898 & 0.0 & 43.7 & 0.35/0.59/0.83 \\
Square weak (B) & 0.5 & 0.15 & 0.591 & 0.409 & 0.930 & 0.0 & 44.2 & 0.34/0.60/0.85 \\
\midrule
Can strong & 0.1 & 0.85 & 0.844 & 0.085 & 0.375 & 0.24 & 33.5 & 0.76/0.81/0.85 \\
Can strong & 0.2 & 0.73 & 0.927 & 0.144 & 0.750 & 0.24 & 30.9 & 0.76/0.84/0.92 \\
Can strong & 0.3 & 0.65 & 0.928 & 0.237 & 0.781 & 0.19 & 36.4 & 0.71/0.81/0.92 \\
Can strong & 0.4 & 0.49 & 0.973 & 0.398 & 0.938 & 0.16 & 38.0 & 0.63/0.78/0.94 \\
Can strong & 0.5 & 0.45 & 0.970 & 0.449 & 0.938 & 0.15 & 38.3 & 0.60/0.77/0.93 \\
\midrule
Push-T mid (60k) & 0.1 & 0.85 & 0.266 & 0.029 & 0.183 & 0.44 & 19.6 & 0.27/0.32/0.36 \\
Push-T mid (60k) & 0.2 & 0.80 & 0.283 & 0.029 & 0.252 & 0.28 & 22.6 & 0.29/0.35/0.41 \\
Push-T mid (60k) & 0.3 & 0.73 & 0.312 & 0.029 & 0.348 & 0.25 & 23.8 & 0.31/0.39/0.47 \\
Push-T mid (60k) & 0.4 & 0.67 & 0.327 & 0.057 & 0.409 & 0.25 & 23.9 & 0.32/0.42/0.52 \\
Push-T mid (60k) & 0.5 & 0.49 & 0.392 & 0.171 & 0.609 & 0.17 & 26.8 & 0.34/0.50/0.65 \\
\bottomrule
\end{tabular}
\caption{Complete conformal-deferral sweeps on all ten runs (signal: boundary coherence on strong runs, embedding-OOD on weak runs): coverage, retained success, realized false-deferral, deferred-failure recall, median handoff (fraction of episode), replans saved per deferred failure, and expected utility at fallback success probabilities 0.3/0.6/0.9 with fallback cost $c{=}0$ (Fig.~\ref{supp:fig:supp-heatmap} sweeps the cost).}
\label{supp:tab:supp-yield}
\end{table*}

\begin{table*}[!t]
\centering\small
\begin{tabular}{p{0.43\textwidth}cccccc}
\toprule
condition & $n$ & helped & hurt & $\Delta$ (pp) & 95\% CI (pp) & CI half-width (pp) \\
\midrule
Push-T strong (dev), committed, $p_{90}$ --- early pilot & 75 & 15 & 13 & +2.7 & [-11.2, +16.5] & 13.8 \\
Push-T mid (60k ckpt, SR 24.5\%), committed, $p_{90}$ & 200 & 25 & 24 & +0.5 & [-6.4, +7.4] & 6.9 \\
Push-T strong (dev), committed, $p_{90}$ --- extension (frozen $\tau$, seeds 500--1999) & 1500 & 282 & 278 & +0.3 & [-2.8, +3.4] & 3.1 \\
Push-T strong (dev), committed, $p_{86}$ & 150 & 27 & 32 & -3.3 & [-13.4, +6.7] & 10.0 \\
Push-T strong (dev), committed, $p_{90}$ & 150 & 29 & 20 & +6.0 & [-3.1, +15.1] & 9.1 \\
Push-T strong (dev), committed, $p_{94}$ & 150 & 30 & 29 & +0.7 & [-9.4, +10.7] & 10.0 \\
Push-T strong (dev), consensus, $p_{86}$ & 150 & 31 & 35 & -2.7 & [-13.3, +7.9] & 10.6 \\
Push-T strong (dev), consensus, $p_{90}$ & 150 & 35 & 28 & +4.7 & [-5.7, +15.0] & 10.4 \\
Push-T strong (dev), consensus, $p_{94}$ & 150 & 32 & 31 & +0.7 & [-9.7, +11.0] & 10.4 \\
Push-T strong (dev), committed, $p_{90}$ --- \textbf{pooled confirmatory ($n{=}2000$)} & 2000 & 377 & 372 & +0.25 & [-2.4, +2.9] & 2.7 \\
Square weak (A), committed, $p_{90}$, \textbf{OOD gate} & 150 & 8 & 8 & +0.0 & [-5.2, +5.2] & 5.2 \\
Square weak (A), consensus, $p_{90}$, \textbf{OOD gate} & 150 & 10 & 4 & +4.0 & [-0.9, +8.9] & 4.9 \\
Push-T strong (dev), committed, $p_{90}$ --- \textbf{confirmatory main} & 500 & 95 & 94 & +0.2 & [-5.2, +5.6] & 5.4 \\
Square weak (seed A), committed, $p_{90}$ & 150 & 7 & 6 & +0.7 & [-4.0, +5.4] & 4.7 \\
Square weak (seed A), consensus, $p_{90}$ & 150 & 7 & 5 & +1.3 & [-3.2, +5.9] & 4.5 \\
\bottomrule
\end{tabular}
\caption{All paired re-sampling-repair conditions: discordant counts (helped/hurt), success-rate change with 95\% CI (paired normal approximation), and 95\% interval half-width (not a power-based MDE). Pairing via common initial seeds and shared sampling streams up to first intervention. On gate firing, \emph{committed} re-samples $K$ fresh chunks and executes the medoid of the cluster most coherent with the committed continuation; \emph{consensus} executes the majority-cluster medoid; $p_{x}$ = gate threshold at the $x$-th percentile of baseline replan-level coherence scores.}
\label{supp:tab:supp-repair}
\end{table*}

\begin{table*}[!htbp]
\centering\small
\begin{tabular}{llcccc}
\toprule
run & type & $n$ & bound.\ coh & STAC-MMD & OOD \\
\midrule
Push-T strong (dev) & near-miss & 39 & 0.693 & 0.666 & 0.476 \\
Push-T strong (dev) & oscillating & 5 & 0.765 & 0.825 & 0.613 \\
Push-T strong (dev) & other & 3 & 0.677 & 0.684 & 0.847 \\
Push-T strong (dev) & stalled & 7 & 0.454 & 0.747 & 0.301 \\
\midrule
Push-T strong (seed A) & near-miss & 47 & 0.736 & 0.697 & 0.629 \\
Push-T strong (seed A) & oscillating & 8 & 0.917 & 0.887 & 0.632 \\
Push-T strong (seed A) & other & 7 & 0.617 & 0.881 & 0.561 \\
Push-T strong (seed A) & stalled & 4 & 0.512 & 0.812 & 0.670 \\
\midrule
Push-T strong (seed B) & near-miss & 54 & 0.657 & 0.630 & 0.572 \\
Push-T strong (seed B) & oscillating & 5 & 0.816 & 0.834 & 0.648 \\
Push-T strong (seed B) & other & 4 & 0.523 & 0.509 & 0.779 \\
\midrule
Push-T weak (w1) & near-miss & 31 & 0.688 & 0.705 & 0.634 \\
Push-T weak (w1) & oscillating & 14 & 0.692 & 0.942 & 0.707 \\
Push-T weak (w1) & other & 42 & 0.595 & 0.873 & 0.754 \\
Push-T weak (w1) & stalled & 25 & 0.449 & 0.944 & 0.734 \\
\midrule
Push-T weak (w2) & near-miss & 26 & 0.735 & 0.709 & 0.565 \\
Push-T weak (w2) & oscillating & 14 & 0.801 & 0.814 & 0.571 \\
Push-T weak (w2) & other & 47 & 0.721 & 0.831 & 0.650 \\
Push-T weak (w2) & stalled & 25 & 0.585 & 0.839 & 0.681 \\
\midrule
Push-T weak (w3) & near-miss & 28 & 0.622 & 0.655 & 0.564 \\
Push-T weak (w3) & oscillating & 10 & 0.754 & 0.824 & 0.785 \\
Push-T weak (w3) & other & 45 & 0.613 & 0.752 & 0.642 \\
Push-T weak (w3) & stalled & 26 & 0.429 & 0.825 & 0.769 \\
\midrule
Push-T mid (60k) & near-miss & 30 & 0.650 & 0.773 & 0.713 \\
Push-T mid (60k) & oscillating & 15 & 0.855 & 0.880 & 0.859 \\
Push-T mid (60k) & other & 45 & 0.724 & 0.837 & 0.747 \\
Push-T mid (60k) & stalled & 25 & 0.653 & 0.911 & 0.817 \\
\bottomrule
\end{tabular}
\caption{Automatic failure taxonomy on all seven Push-T runs: per-type counts and per-type detection AUROC (type-vs-success) for three representative signals. Heuristic labels: near-miss = maximum normalized coverage $\ge$0.8; stalled = bottom-quartile late motion; oscillating = top-quartile mean coherence; other = remainder. Quartiles are per run among failures; coherence-based labels are not independent of coherence detection.}
\label{supp:tab:supp-taxonomy}
\end{table*}

\begin{table*}[!htbp]
\centering\small
\begin{tabular}{lccccc}
\toprule
signal & strong actual & counterfactual & degraded actual & gap & comp.\ share \\
\midrule
Boundary coh.\ (min) & 0.689 & 0.625 & 0.630 & -0.059 & 109\% \\
STAC (MMD) & 0.693 & 0.737 & 0.802 & +0.109 & 40\% \\
Embedding OOD & 0.572 & 0.591 & 0.668 & +0.095 & 19\% \\
\midrule
\multicolumn{6}{p{0.94\textwidth}}{\footnotesize failure mix (near-miss/stalled/oscillating/other): strong 0.77/0.06/0.10/0.08; crop-ablated 0.26/0.23/0.11/0.40; undertrained 0.26/0.22/0.13/0.39} \\
\bottomrule
\end{tabular}
\caption{Composition-reweighting decomposition of the strong-vs-degraded Push-T gap, using $\mathrm{AUROC}=\sum_t w_t\,\mathrm{AUROC}_t$ over failure types (success set fixed). ``Counterfactual'' holds the strong regime's per-type AUROCs and swaps in the crop-ablated regime's failure mix; the composition share is the fraction of the actual gap this swap covers. This decomposition is descriptive under heuristic labels. Oscillation is coherence-defined, quartiles are per run, and no independent-label sensitivity or causal mechanism is established. The undertrained 60k checkpoint's mix is nearly identical to the crop-ablated mix.}
\label{supp:tab:supp-reweight}
\end{table*}

\begin{table*}[!htbp]
\centering\small
\begin{tabular}{lccccccc}
\toprule
run & $R_{\mathrm{ref}}$ & TO$_{c_t=0}$ & alarm$_{c_t=0}$ & TO$_{c_t=.2}$ & alarm$_{c_t=.2}$ & comb$-$TO$_{c_t=.2}$ & break-even $c_t$ \\
\midrule
Push-T strong (dev) & 26.7 & 0.856 & 0.708 & 0.659 & 0.556 & +0.000 & ---/---/--- \\
Push-T strong (seed A) & 28.7 & 0.824 & 0.671 & 0.627 & 0.535 & +0.000 & ---/---/--- \\
Push-T strong (seed B) & 28.3 & 0.832 & 0.653 & 0.635 & 0.524 & +0.000 & ---/---/--- \\
Can strong & 24.3 & 0.912 & 0.837 & 0.737 & 0.696 & +0.007 & 0.815/0.505/0.195 \\
Push-T weak (w1) & 33.8 & 0.701 & 0.516 & 0.534 & 0.428 & +0.027 & ---/---/--- \\
Square weak (A) & 42.4 & 0.704 & 0.633 & 0.564 & 0.557 & +0.036 & 0.195/0.235/--- \\
Square weak (B) & 45.5 & 0.659 & 0.599 & 0.538 & 0.557 & +0.062 & 0.110/0.145/0.225 \\
\bottomrule
\end{tabular}
\caption{Time-priced utility on the seven analyzed runs: best pure timeout vs.\ best conformal alarm at $p_{\mathrm{fb}}{=}0.6$ under execution cost $c_t\in\{0,0.2\}$; the combined-rule column gives best(alarm-or-timeout) minus best timeout at $c_t{=}0.2$ (the combined family contains pure timeout, so it is never negative); the last column lists the first scanned $c_t$ where the best alarm utility is at least
the best timeout utility, per fallback probability $p_{\mathrm{fb}}\in\{.3,.6,.9\}$
(step .005, range $0\le c_t\le1$; --- = no crossing found). Each family is reoptimized
at each cost, unlike the fixed-policy rows in main Table~3. The strong Push-T combined
rule equals timeout at the displayed $p_{\mathrm{fb}}=.6,c_t=.2$, but small gains occur
elsewhere in the saved grid. The pure alarm has no crossing on strong Push-T in the
evaluated scan; Square and Can crossings depend on fallback probability. Utility
differences are calculated before rounding, so subtracting displayed entries can differ
from the reported difference by .001.}
\label{supp:tab:supp-utime}
\end{table*}

\begin{table*}[t]
\centering\small
\begin{tabular}{lcccc}
\toprule
control & bcoh (min) & STAC-MMD & dispersion & OOD \\
\midrule
variable-length max-agg (reference) & 0.668 & 0.692 & 0.599 & 0.486 \\
fixed-horizon (policy keeps acting) & 0.400 & 0.588 & 0.438 & 0.488 \\
absorbing (robot frozen after success) & 0.324 & 0.588 & 0.464 & 0.488 \\
\bottomrule
\end{tabular}
\caption{Fixed-horizon and absorbing sanity checks, Push-T dev seed only (300 episodes
each); see \S\ref{supp:sec:leakage} for why these are supporting rather than primary
evidence.}
\label{supp:tab:supp-absorbing}
\end{table*}

\end{document}